\documentclass[11pt,a4paper]{article}
\usepackage[utf8]{inputenc}
\usepackage[T1]{fontenc}
\usepackage{lmodern}
\usepackage[margin=25mm]{geometry}
\usepackage{booktabs}
\usepackage{multirow}
\usepackage{graphicx}
\usepackage{xcolor}
\usepackage{amsmath}
\usepackage[round,authoryear]{natbib}
\usepackage[hidelinks]{hyperref}
\usepackage{url}
\usepackage{subcaption}
\usepackage{tikz}
\usetikzlibrary{positioning,fit,backgrounds,arrows.meta}
\usepackage{pgfplots}
\pgfplotsset{compat=1.18}
\definecolor{cWeb}{HTML}{2A78D6}
\definecolor{cColmap}{HTML}{EB6834}
\definecolor{cMeta}{HTML}{1BAF7A}
\definecolor{cOdm}{HTML}{EDA100}

\newcommand{\websfm}{WebSfM}
\newcommand{\version}{1.0.0}       %
\newcommand{\versiondoi}{10.5281/zenodo.24905981} %
\newcommand{\datadoi}{10.5281/zenodo.25188047}    %
\newcommand{\swdoi}[1]{\href{https://doi.org/#1}{\nolinkurl{doi:#1}}}
\newcommand{\todo}[1]{\textcolor{red}{[TODO: #1]}}

\newcommand{\generated}[2]{\IfFileExists{tables/#1.tex}{\input{tables/#1}}{#2}}
\newif\ifrunnumbers
\IfFileExists{tables/numbers.tex}{\runnumberstrue\expandafter\def\csname rn:abl.courtyard.cpuDepth\endcsname{14}
\expandafter\def\csname rn:abl.courtyard.cpuMatch\endcsname{12}
\expandafter\def\csname rn:abl.courtyard.singleSparse\endcsname{1.5}
\expandafter\def\csname rn:abl.courtyard.serialDetect\endcsname{4.2}
\expandafter\def\csname rn:abl.courtyard.serialDense\endcsname{3.7}
\expandafter\def\csname rn:abl.cpuDepth\endcsname{14}
\expandafter\def\csname rn:abl.cpuMatch\endcsname{12}
\expandafter\def\csname rn:abl.singleSparse\endcsname{1.5}
\expandafter\def\csname rn:abl.serialDetect\endcsname{4.2}
\expandafter\def\csname rn:abl.serialDense\endcsname{3.7}
\expandafter\def\csname rn:abl.singleSparseShare\endcsname{7}
\expandafter\def\csname rn:eth3d.registration\endcsname{\websfm{}, COLMAP and Metashape register every camera of every scene, the low-texture interiors included}
\expandafter\def\csname rn:eth3d.accuracySentence\endcsname{better on office and South Building; behind on courtyard, delivery\_area, pipes, playground and terrace by 0.12--0.76\,mm}
\expandafter\def\csname rn:eth3d.metaAheadScenes\endcsname{five of the six ETH3D scenes}
\expandafter\def\csname rn:eth3d.behindMax\endcsname{0.8}
\expandafter\def\csname rn:eth3d.behindRange\endcsname{0.12--0.76}
\expandafter\def\csname rn:eth3d.webRepeats\endcsname{three times}
\expandafter\def\csname rn:eth3d.metaRepeats\endcsname{five times}
\expandafter\def\csname rn:eth3d.colmapRepeats\endcsname{five times}
\expandafter\def\csname rn:eth3d.repeats\endcsname{three}
\expandafter\def\csname rn:eth3d.webSpread\endcsname{0.02}
\expandafter\def\csname rn:eth3d.metaSpread\endcsname{0.74}
\expandafter\def\csname rn:eth3d.webFailed\endcsname{none}
\expandafter\def\csname rn:eth3d.metaFailed\endcsname{four of its 30 runs (two on office, one on playground and one on terrace)}
\expandafter\def\csname rn:eth3d.metaFailRange\endcsname{0.3--2.4}
\expandafter\def\csname rn:eth3d.failFactor\endcsname{ten}
\expandafter\def\csname rn:eth3d.colmapFactor\endcsname{two to thirteen}
\expandafter\def\csname rn:eth3d.metaTimeRange\endcsname{2.5--6.6}
\expandafter\def\csname rn:eth3d.figYmax\endcsname{50}
\expandafter\def\csname rn:eth3d.fasterThanColmap\endcsname{zero of the six}
\expandafter\def\csname rn:eth3d.colmapTimeClause\endcsname{longer than COLMAP on every ETH3D scene}
\expandafter\def\csname rn:drone.EuroSDR.web\endcsname{21.3 / 13.4}
\expandafter\def\csname rn:drone.EuroSDR.colmap\endcsname{78.0 / 596.1}
\expandafter\def\csname rn:drone.EuroSDR.glomap\endcsname{82.2 / 700.8}
\expandafter\def\csname rn:drone.EuroSDR.meta\endcsname{3.8 / 3.6}
\expandafter\def\csname rn:drone.EuroSDR.odm\endcsname{3.8 / 3.6}
\expandafter\def\csname rn:drone.UseGeo.web\endcsname{3.8 / 7.4}
\expandafter\def\csname rn:drone.UseGeo.colmap\endcsname{3.8 / 3.3}
\expandafter\def\csname rn:drone.UseGeo.glomap\endcsname{3.8 / 3.0}
\expandafter\def\csname rn:drone.UseGeo.meta\endcsname{3.3 / 8.6}
\expandafter\def\csname rn:drone.UseGeo.odm\endcsname{4.5 / 16.5}
\expandafter\def\csname rn:drone.EuroSDR.colmapV\endcsname{6.0--7.0}
\expandafter\def\csname rn:drone.UseGeo.hRange\endcsname{3.3--4.5}
\expandafter\def\csname rn:drone.bestHorizontal\endcsname{ODM on EuroSDR, Metashape on UseGeo}
\expandafter\def\csname rn:drone.metaTimeRatio\endcsname{1.4--1.9}
\expandafter\def\csname rn:drone.colmapTimeRatio\endcsname{0.13--0.46}
\expandafter\def\csname rn:drone.colmapPointsMore\endcsname{26--44}
\expandafter\def\csname rn:rtk.EuroSDR.web\endcsname{0.9 / 1.1}
\expandafter\def\csname rn:rtk.EuroSDR.webMean\endcsname{$-0.7$}
\expandafter\def\csname rn:rtk.EuroSDR.meta\endcsname{1.0 / 1.6}
\expandafter\def\csname rn:rtk.EuroSDR.metaMean\endcsname{$-1.5$}
\expandafter\def\csname rn:rtk.discussClose\endcsname{its checkpoint heights with RTK are closer than Metashape's, by under 1\,cm}
\expandafter\def\csname rn:rtk.heightSentence\endcsname{\websfm's checkpoint heights are closer than Metashape's, by 0.5\,cm on EuroSDR}
\expandafter\def\csname rn:rtk.offsetSentence\endcsname{on EuroSDR both are within 1.5\,cm of it.}
\expandafter\def\csname rn:film.cgWebReg\endcsname{all 37}
\expandafter\def\csname rn:film.cgMetaReg\endcsname{37}
\expandafter\def\csname rn:film.cgWebChk\endcsname{1.08 / 1.02}
\expandafter\def\csname rn:film.cgMetaMoreChk\endcsname{1.20 / 1.31}
\expandafter\def\csname rn:film.cgWebNmad\endcsname{0.73}
\expandafter\def\csname rn:film.cgMetaNmadRange\endcsname{0.78--0.90}
\expandafter\def\csname rn:film.cgWebCov\endcsname{62}
\expandafter\def\csname rn:film.cgMetaCovRange\endcsname{65}
\expandafter\def\csname rn:film.cgColmapV\endcsname{13.2}
\expandafter\def\csname rn:film.cgSentence\endcsname{\websfm{} and Metashape both register all 37 scans at their defaults, and the checkpoints (horizontal / vertical RMS) are 1.08 / 1.02\,m for \websfm{} and 1.08 / 0.88\,m for Metashape (1.20 / 1.31\,m with more tie points and guided matching)}
\expandafter\def\csname rn:film.ilWebReg\endcsname{124}
\expandafter\def\csname rn:film.ilMetaReg\endcsname{all 125}
\expandafter\def\csname rn:film.ilHDiff\endcsname{0.2}
\expandafter\def\csname rn:film.ilWebV\endcsname{1.03}
\expandafter\def\csname rn:film.ilMetaV\endcsname{0.98}
\expandafter\def\csname rn:film.ilColmapV\endcsname{156}
\expandafter\def\csname rn:dense.webMean\endcsname{74.0}
\expandafter\def\csname rn:dense.colmapMean\endcsname{58.4}
\expandafter\def\csname rn:dense.mediumMean\endcsname{69.6}
\expandafter\def\csname rn:dense.highMean\endcsname{69.3}
\expandafter\def\csname rn:dense.winsVsColmap\endcsname{six of six}
\expandafter\def\csname rn:dense.winsVsMedium\endcsname{three of six}
\expandafter\def\csname rn:dense.webAheadScenes\endcsname{office, pipes and terrace}
\expandafter\def\csname rn:dense.timeVsMedium\endcsname{1.8}
\expandafter\def\csname rn:dense.timeVsHigh\endcsname{0.5}
\expandafter\def\csname rn:pipe.webPeak\endcsname{14}
\expandafter\def\csname rn:pipe.metaPeak\endcsname{14}
\expandafter\def\csname rn:pipe.odmPeak\endcsname{36}
\expandafter\def\csname rn:lidar.bowlWeb\endcsname{$-0.41$}
\expandafter\def\csname rn:lidar.bowlMeta\endcsname{$-0.51$}
\expandafter\def\csname rn:lidar.bowlOdm\endcsname{$-0.44$}
\expandafter\def\csname rn:lidar.domeWeb\endcsname{2.6}
\expandafter\def\csname rn:lidar.domeMeta\endcsname{1.9}
\expandafter\def\csname rn:lidar.domeOdm\endcsname{2.5}
\expandafter\def\csname rn:lidar.pointsRatio\endcsname{1.8 to 3.1}
\expandafter\def\csname rn:mill.peak\endcsname{16.8}
\expandafter\def\csname rn:mill.points\endcsname{160}
\expandafter\def\csname rn:mill.depthGB\endcsname{27}
\expandafter\def\csname rn:mill.time\endcsname{3\,h\,26\,min}
\expandafter\def\csname rn:mill.cameras\endcsname{1,940}
\expandafter\def\csname rn:mill.sparse\endcsname{1.36}
\expandafter\def\csname rn:mill.depthMaps\endcsname{1,940}
\expandafter\def\csname rn:mill.medianH\endcsname{0.24}
\expandafter\def\csname rn:mill.medianV\endcsname{0.15}
\expandafter\def\csname rn:mill.depthShare\endcsname{40}
\expandafter\def\csname rn:mill.orthoShare\endcsname{30}
\expandafter\def\csname rn:laptop.sparseRuns\endcsname{three}
\expandafter\def\csname rn:laptop.sparseFactor\endcsname{1.1}
\expandafter\def\csname rn:laptop.detectFactor\endcsname{0.6}
\expandafter\def\csname rn:laptop.matchFactor\endcsname{1.6}
\expandafter\def\csname rn:laptop.reconFactor\endcsname{0.5}
\expandafter\def\csname rn:laptop.denseRuns\endcsname{three}
\expandafter\def\csname rn:laptop.denseFactor\endcsname{2.0}
\expandafter\def\csname rn:laptop.depthFactor\endcsname{2.2}
\expandafter\def\csname rn:laptop.fusionFactor\endcsname{0.7}
\expandafter\def\csname rn:laptop.densePointsDiff\endcsname{0.02}
\expandafter\def\csname rn:laptop.f1\endcsname{80.5}
\expandafter\def\csname rn:fiord.runs\endcsname{three}
\expandafter\def\csname rn:fiord.webMedian\endcsname{0.160}
\expandafter\def\csname rn:fiord.webRegistered\endcsname{104}
\expandafter\def\csname rn:fiord.total\endcsname{106}
\expandafter\def\csname rn:filmCommon.cgCells\endcsname{340}
\expandafter\def\csname rn:filmCommon.cgWebNmad\endcsname{0.73}
\expandafter\def\csname rn:filmCommon.cgMetaNmads\endcsname{0.76 and 0.88}
\expandafter\def\csname rn:filmCommon.cgWebRmse\endcsname{5.02}
\expandafter\def\csname rn:filmCommon.cgMetaRmses\endcsname{2.31 and 2.20}
\expandafter\def\csname rn:filmCommon.cgUncovered\endcsname{0.03}
\expandafter\def\csname rn:filmCommon.ilCells\endcsname{646}
\expandafter\def\csname rn:filmCommon.ilWeb\endcsname{20.36 / 1.41}
\expandafter\def\csname rn:filmCommon.ilMeta\endcsname{14.57 / 1.29}
\expandafter\def\csname rn:cgFig.webMean\endcsname{$-0.44$}
\expandafter\def\csname rn:cgFig.webNmad\endcsname{0.73}
\expandafter\def\csname rn:cgFig.metaMean\endcsname{$-0.60$}
\expandafter\def\csname rn:cgFig.metaNmad\endcsname{0.78}
\expandafter\def\csname rn:cgFig.metaBothMean\endcsname{$-0.23$}
\expandafter\def\csname rn:cgFig.metaBothNmad\endcsname{0.76}
\expandafter\def\csname rn:cgFig.spearman\endcsname{0.69}
\expandafter\def\csname rn:cgFig.pearson3m\endcsname{0.69}
\expandafter\def\csname rn:cgFig.within3m\endcsname{94}

}{}
\newcommand{\rn}[2]{\ifrunnumbers\ifcsname rn:#1\endcsname\csname rn:#1\endcsname\else
  \textcolor{red}{[#1?]}\fi\else#2\fi}

\IfFileExists{tables/bal.csv}{}{}
\IfFileExists{tables/bal-macros.tex}{

\newcommand{\balFinished}{all 98}
\newcommand{\balWithinOne}{96}
\newcommand{\balCostMedian}{$-0.014$\,\%}
\newcommand{\balTimeMedian}{1.0}
\newcommand{\balTimeSmall}{0.8}
\newcommand{\balTimeLarge}{1.4}
\expandafter\def\csname bal:ladybug-49:web\endcsname{1}
\expandafter\def\csname bal:ladybug-49:ceres\endcsname{2}
\expandafter\def\csname bal:ladybug-49:cost\endcsname{$+0.00001$\,\%}
\expandafter\def\csname bal:ladybug-49:ceresIters\endcsname{32}
\expandafter\def\csname bal:ladybug-49:ceresEnd\endcsname{convergence}
\expandafter\def\csname bal:trafalgar-21:web\endcsname{0}
\expandafter\def\csname bal:trafalgar-21:ceres\endcsname{0}
\expandafter\def\csname bal:trafalgar-21:cost\endcsname{$-0.00003$\,\%}
\expandafter\def\csname bal:trafalgar-21:ceresIters\endcsname{8}
\expandafter\def\csname bal:trafalgar-21:ceresEnd\endcsname{convergence}
\expandafter\def\csname bal:ladybug-73:web\endcsname{1}
\expandafter\def\csname bal:ladybug-73:ceres\endcsname{1}
\expandafter\def\csname bal:ladybug-73:cost\endcsname{$+0.00004$\,\%}
\expandafter\def\csname bal:ladybug-73:ceresIters\endcsname{10}
\expandafter\def\csname bal:ladybug-73:ceresEnd\endcsname{convergence}
\expandafter\def\csname bal:trafalgar-39:web\endcsname{1}
\expandafter\def\csname bal:trafalgar-39:ceres\endcsname{1}
\expandafter\def\csname bal:trafalgar-39:cost\endcsname{$+0.00039$\,\%}
\expandafter\def\csname bal:trafalgar-39:ceresIters\endcsname{13}
\expandafter\def\csname bal:trafalgar-39:ceresEnd\endcsname{convergence}
\expandafter\def\csname bal:trafalgar-50:web\endcsname{1}
\expandafter\def\csname bal:trafalgar-50:ceres\endcsname{1}
\expandafter\def\csname bal:trafalgar-50:cost\endcsname{$-0.00002$\,\%}
\expandafter\def\csname bal:trafalgar-50:ceresIters\endcsname{8}
\expandafter\def\csname bal:trafalgar-50:ceresEnd\endcsname{convergence}
\expandafter\def\csname bal:dubrovnik-16:web\endcsname{0}
\expandafter\def\csname bal:dubrovnik-16:ceres\endcsname{0}
\expandafter\def\csname bal:dubrovnik-16:cost\endcsname{$-0.00000$\,\%}
\expandafter\def\csname bal:dubrovnik-16:ceresIters\endcsname{7}
\expandafter\def\csname bal:dubrovnik-16:ceresEnd\endcsname{convergence}
\expandafter\def\csname bal:ladybug-138:web\endcsname{2}
\expandafter\def\csname bal:ladybug-138:ceres\endcsname{4}
\expandafter\def\csname bal:ladybug-138:cost\endcsname{$-0.00045$\,\%}
\expandafter\def\csname bal:ladybug-138:ceresIters\endcsname{32}
\expandafter\def\csname bal:ladybug-138:ceresEnd\endcsname{convergence}
\expandafter\def\csname bal:trafalgar-126:web\endcsname{2}
\expandafter\def\csname bal:trafalgar-126:ceres\endcsname{3}
\expandafter\def\csname bal:trafalgar-126:cost\endcsname{$-0.22$\,\%}
\expandafter\def\csname bal:trafalgar-126:ceresIters\endcsname{24}
\expandafter\def\csname bal:trafalgar-126:ceresEnd\endcsname{convergence}
\expandafter\def\csname bal:trafalgar-138:web\endcsname{3}
\expandafter\def\csname bal:trafalgar-138:ceres\endcsname{3}
\expandafter\def\csname bal:trafalgar-138:cost\endcsname{$+0.00000$\,\%}
\expandafter\def\csname bal:trafalgar-138:ceresIters\endcsname{27}
\expandafter\def\csname bal:trafalgar-138:ceresEnd\endcsname{convergence}
\expandafter\def\csname bal:ladybug-318:web\endcsname{4}
\expandafter\def\csname bal:ladybug-318:ceres\endcsname{3}
\expandafter\def\csname bal:ladybug-318:cost\endcsname{$+0.0029$\,\%}
\expandafter\def\csname bal:ladybug-318:ceresIters\endcsname{14}
\expandafter\def\csname bal:ladybug-318:ceresEnd\endcsname{convergence}
\expandafter\def\csname bal:trafalgar-161:web\endcsname{4}
\expandafter\def\csname bal:trafalgar-161:ceres\endcsname{4}
\expandafter\def\csname bal:trafalgar-161:cost\endcsname{$-0.26$\,\%}
\expandafter\def\csname bal:trafalgar-161:ceresIters\endcsname{31}
\expandafter\def\csname bal:trafalgar-161:ceresEnd\endcsname{convergence}
\expandafter\def\csname bal:trafalgar-170:web\endcsname{4}
\expandafter\def\csname bal:trafalgar-170:ceres\endcsname{5}
\expandafter\def\csname bal:trafalgar-170:cost\endcsname{$+0.021$\,\%}
\expandafter\def\csname bal:trafalgar-170:ceresIters\endcsname{29}
\expandafter\def\csname bal:trafalgar-170:ceresEnd\endcsname{convergence}
\expandafter\def\csname bal:trafalgar-174:web\endcsname{4}
\expandafter\def\csname bal:trafalgar-174:ceres\endcsname{4}
\expandafter\def\csname bal:trafalgar-174:cost\endcsname{$+0.012$\,\%}
\expandafter\def\csname bal:trafalgar-174:ceresIters\endcsname{24}
\expandafter\def\csname bal:trafalgar-174:ceresEnd\endcsname{convergence}
\expandafter\def\csname bal:trafalgar-193:web\endcsname{4}
\expandafter\def\csname bal:trafalgar-193:ceres\endcsname{4}
\expandafter\def\csname bal:trafalgar-193:cost\endcsname{$+0.00059$\,\%}
\expandafter\def\csname bal:trafalgar-193:ceresIters\endcsname{25}
\expandafter\def\csname bal:trafalgar-193:ceresEnd\endcsname{convergence}
\expandafter\def\csname bal:trafalgar-201:web\endcsname{11}
\expandafter\def\csname bal:trafalgar-201:ceres\endcsname{2}
\expandafter\def\csname bal:trafalgar-201:cost\endcsname{$-3.3$\,\%}
\expandafter\def\csname bal:trafalgar-201:ceresIters\endcsname{8}
\expandafter\def\csname bal:trafalgar-201:ceresEnd\endcsname{convergence}
\expandafter\def\csname bal:trafalgar-206:web\endcsname{9}
\expandafter\def\csname bal:trafalgar-206:ceres\endcsname{4}
\expandafter\def\csname bal:trafalgar-206:cost\endcsname{$-0.34$\,\%}
\expandafter\def\csname bal:trafalgar-206:ceresIters\endcsname{26}
\expandafter\def\csname bal:trafalgar-206:ceresEnd\endcsname{convergence}
\expandafter\def\csname bal:trafalgar-215:web\endcsname{4}
\expandafter\def\csname bal:trafalgar-215:ceres\endcsname{4}
\expandafter\def\csname bal:trafalgar-215:cost\endcsname{$+0.0018$\,\%}
\expandafter\def\csname bal:trafalgar-215:ceresIters\endcsname{26}
\expandafter\def\csname bal:trafalgar-215:ceresEnd\endcsname{convergence}
\expandafter\def\csname bal:ladybug-372:web\endcsname{5}
\expandafter\def\csname bal:ladybug-372:ceres\endcsname{5}
\expandafter\def\csname bal:ladybug-372:cost\endcsname{$-0.0071$\,\%}
\expandafter\def\csname bal:ladybug-372:ceresIters\endcsname{19}
\expandafter\def\csname bal:ladybug-372:ceresEnd\endcsname{convergence}
\expandafter\def\csname bal:trafalgar-225:web\endcsname{5}
\expandafter\def\csname bal:trafalgar-225:ceres\endcsname{4}
\expandafter\def\csname bal:trafalgar-225:cost\endcsname{$+0.00026$\,\%}
\expandafter\def\csname bal:trafalgar-225:ceresIters\endcsname{26}
\expandafter\def\csname bal:trafalgar-225:ceresEnd\endcsname{convergence}
\expandafter\def\csname bal:ladybug-412:web\endcsname{4}
\expandafter\def\csname bal:ladybug-412:ceres\endcsname{18}
\expandafter\def\csname bal:ladybug-412:cost\endcsname{$-1.0$\,\%}
\expandafter\def\csname bal:ladybug-412:ceresIters\endcsname{66}
\expandafter\def\csname bal:ladybug-412:ceresEnd\endcsname{convergence}
\expandafter\def\csname bal:trafalgar-257:web\endcsname{7}
\expandafter\def\csname bal:trafalgar-257:ceres\endcsname{9}
\expandafter\def\csname bal:trafalgar-257:cost\endcsname{$+0.26$\,\%}
\expandafter\def\csname bal:trafalgar-257:ceresIters\endcsname{56}
\expandafter\def\csname bal:trafalgar-257:ceresEnd\endcsname{convergence}
\expandafter\def\csname bal:ladybug-460:web\endcsname{5}
\expandafter\def\csname bal:ladybug-460:ceres\endcsname{6}
\expandafter\def\csname bal:ladybug-460:cost\endcsname{$-0.066$\,\%}
\expandafter\def\csname bal:ladybug-460:ceresIters\endcsname{20}
\expandafter\def\csname bal:ladybug-460:ceresEnd\endcsname{convergence}
\expandafter\def\csname bal:ladybug-539:web\endcsname{5}
\expandafter\def\csname bal:ladybug-539:ceres\endcsname{34}
\expandafter\def\csname bal:ladybug-539:cost\endcsname{$-1.3$\,\%}
\expandafter\def\csname bal:ladybug-539:ceresIters\endcsname{97}
\expandafter\def\csname bal:ladybug-539:ceresEnd\endcsname{convergence}
\expandafter\def\csname bal:final-93:web\endcsname{1}
\expandafter\def\csname bal:final-93:ceres\endcsname{1}
\expandafter\def\csname bal:final-93:cost\endcsname{$-0.00001$\,\%}
\expandafter\def\csname bal:final-93:ceresIters\endcsname{4}
\expandafter\def\csname bal:final-93:ceresEnd\endcsname{convergence}
\expandafter\def\csname bal:ladybug-598:web\endcsname{11}
\expandafter\def\csname bal:ladybug-598:ceres\endcsname{20}
\expandafter\def\csname bal:ladybug-598:cost\endcsname{$-0.14$\,\%}
\expandafter\def\csname bal:ladybug-598:ceresIters\endcsname{60}
\expandafter\def\csname bal:ladybug-598:ceresEnd\endcsname{convergence}
\expandafter\def\csname bal:ladybug-646:web\endcsname{14}
\expandafter\def\csname bal:ladybug-646:ceres\endcsname{42}
\expandafter\def\csname bal:ladybug-646:cost\endcsname{$-1.3$\,\%}
\expandafter\def\csname bal:ladybug-646:ceresIters\endcsname{101}
\expandafter\def\csname bal:ladybug-646:ceresEnd\endcsname{no convergence}
\expandafter\def\csname bal:venice-52:web\endcsname{23}
\expandafter\def\csname bal:venice-52:ceres\endcsname{21}
\expandafter\def\csname bal:venice-52:cost\endcsname{$-2.2$\,\%}
\expandafter\def\csname bal:venice-52:ceresIters\endcsname{101}
\expandafter\def\csname bal:venice-52:ceresEnd\endcsname{no convergence}
\expandafter\def\csname bal:ladybug-707:web\endcsname{23}
\expandafter\def\csname bal:ladybug-707:ceres\endcsname{29}
\expandafter\def\csname bal:ladybug-707:cost\endcsname{$-0.091$\,\%}
\expandafter\def\csname bal:ladybug-707:ceresIters\endcsname{57}
\expandafter\def\csname bal:ladybug-707:ceresEnd\endcsname{convergence}
\expandafter\def\csname bal:ladybug-783:web\endcsname{10}
\expandafter\def\csname bal:ladybug-783:ceres\endcsname{11}
\expandafter\def\csname bal:ladybug-783:cost\endcsname{$-0.059$\,\%}
\expandafter\def\csname bal:ladybug-783:ceresIters\endcsname{19}
\expandafter\def\csname bal:ladybug-783:ceresEnd\endcsname{convergence}
\expandafter\def\csname bal:dubrovnik-88:web\endcsname{4}
\expandafter\def\csname bal:dubrovnik-88:ceres\endcsname{7}
\expandafter\def\csname bal:dubrovnik-88:cost\endcsname{$+0.0097$\,\%}
\expandafter\def\csname bal:dubrovnik-88:ceresIters\endcsname{28}
\expandafter\def\csname bal:dubrovnik-88:ceresEnd\endcsname{convergence}
\expandafter\def\csname bal:ladybug-810:web\endcsname{9}
\expandafter\def\csname bal:ladybug-810:ceres\endcsname{58}
\expandafter\def\csname bal:ladybug-810:cost\endcsname{$-0.77$\,\%}
\expandafter\def\csname bal:ladybug-810:ceresIters\endcsname{101}
\expandafter\def\csname bal:ladybug-810:ceresEnd\endcsname{no convergence}
\expandafter\def\csname bal:ladybug-856:web\endcsname{9}
\expandafter\def\csname bal:ladybug-856:ceres\endcsname{20}
\expandafter\def\csname bal:ladybug-856:cost\endcsname{$-0.043$\,\%}
\expandafter\def\csname bal:ladybug-856:ceresIters\endcsname{33}
\expandafter\def\csname bal:ladybug-856:ceresEnd\endcsname{convergence}
\expandafter\def\csname bal:ladybug-885:web\endcsname{12}
\expandafter\def\csname bal:ladybug-885:ceres\endcsname{18}
\expandafter\def\csname bal:ladybug-885:cost\endcsname{$-0.054$\,\%}
\expandafter\def\csname bal:ladybug-885:ceresIters\endcsname{28}
\expandafter\def\csname bal:ladybug-885:ceresEnd\endcsname{convergence}
\expandafter\def\csname bal:ladybug-931:web\endcsname{13}
\expandafter\def\csname bal:ladybug-931:ceres\endcsname{11}
\expandafter\def\csname bal:ladybug-931:cost\endcsname{$-0.048$\,\%}
\expandafter\def\csname bal:ladybug-931:ceresIters\endcsname{14}
\expandafter\def\csname bal:ladybug-931:ceresEnd\endcsname{convergence}
\expandafter\def\csname bal:ladybug-969:web\endcsname{7}
\expandafter\def\csname bal:ladybug-969:ceres\endcsname{15}
\expandafter\def\csname bal:ladybug-969:cost\endcsname{$+0.0089$\,\%}
\expandafter\def\csname bal:ladybug-969:ceresIters\endcsname{19}
\expandafter\def\csname bal:ladybug-969:ceresEnd\endcsname{convergence}
\expandafter\def\csname bal:ladybug-1031:web\endcsname{15}
\expandafter\def\csname bal:ladybug-1031:ceres\endcsname{21}
\expandafter\def\csname bal:ladybug-1031:cost\endcsname{$-0.037$\,\%}
\expandafter\def\csname bal:ladybug-1031:ceresIters\endcsname{27}
\expandafter\def\csname bal:ladybug-1031:ceresEnd\endcsname{convergence}
\expandafter\def\csname bal:ladybug-1064:web\endcsname{27}
\expandafter\def\csname bal:ladybug-1064:ceres\endcsname{31}
\expandafter\def\csname bal:ladybug-1064:cost\endcsname{$-0.042$\,\%}
\expandafter\def\csname bal:ladybug-1064:ceresIters\endcsname{36}
\expandafter\def\csname bal:ladybug-1064:ceresEnd\endcsname{convergence}
\expandafter\def\csname bal:ladybug-1118:web\endcsname{37}
\expandafter\def\csname bal:ladybug-1118:ceres\endcsname{48}
\expandafter\def\csname bal:ladybug-1118:cost\endcsname{$-0.32$\,\%}
\expandafter\def\csname bal:ladybug-1118:ceresIters\endcsname{58}
\expandafter\def\csname bal:ladybug-1118:ceresEnd\endcsname{convergence}
\expandafter\def\csname bal:final-394:web\endcsname{23}
\expandafter\def\csname bal:final-394:ceres\endcsname{10}
\expandafter\def\csname bal:final-394:cost\endcsname{$-0.0025$\,\%}
\expandafter\def\csname bal:final-394:ceresIters\endcsname{16}
\expandafter\def\csname bal:final-394:ceresEnd\endcsname{convergence}
\expandafter\def\csname bal:ladybug-1152:web\endcsname{16}
\expandafter\def\csname bal:ladybug-1152:ceres\endcsname{44}
\expandafter\def\csname bal:ladybug-1152:cost\endcsname{$+0.063$\,\%}
\expandafter\def\csname bal:ladybug-1152:ceresIters\endcsname{48}
\expandafter\def\csname bal:ladybug-1152:ceresEnd\endcsname{convergence}
\expandafter\def\csname bal:dubrovnik-135:web\endcsname{6}
\expandafter\def\csname bal:dubrovnik-135:ceres\endcsname{32}
\expandafter\def\csname bal:dubrovnik-135:cost\endcsname{$+2.6$\,\%}
\expandafter\def\csname bal:dubrovnik-135:ceresIters\endcsname{96}
\expandafter\def\csname bal:dubrovnik-135:ceresEnd\endcsname{convergence}
\expandafter\def\csname bal:venice-89:web\endcsname{13}
\expandafter\def\csname bal:venice-89:ceres\endcsname{32}
\expandafter\def\csname bal:venice-89:cost\endcsname{$+0.26$\,\%}
\expandafter\def\csname bal:venice-89:ceresIters\endcsname{101}
\expandafter\def\csname bal:venice-89:ceresEnd\endcsname{no convergence}
\expandafter\def\csname bal:ladybug-1197:web\endcsname{31}
\expandafter\def\csname bal:ladybug-1197:ceres\endcsname{24}
\expandafter\def\csname bal:ladybug-1197:cost\endcsname{$+0.037$\,\%}
\expandafter\def\csname bal:ladybug-1197:ceresIters\endcsname{26}
\expandafter\def\csname bal:ladybug-1197:ceresEnd\endcsname{convergence}
\expandafter\def\csname bal:dubrovnik-142:web\endcsname{28}
\expandafter\def\csname bal:dubrovnik-142:ceres\endcsname{27}
\expandafter\def\csname bal:dubrovnik-142:cost\endcsname{$+0.066$\,\%}
\expandafter\def\csname bal:dubrovnik-142:ceresIters\endcsname{77}
\expandafter\def\csname bal:dubrovnik-142:ceresEnd\endcsname{convergence}
\expandafter\def\csname bal:dubrovnik-150:web\endcsname{5}
\expandafter\def\csname bal:dubrovnik-150:ceres\endcsname{6}
\expandafter\def\csname bal:dubrovnik-150:cost\endcsname{$+0.00015$\,\%}
\expandafter\def\csname bal:dubrovnik-150:ceresIters\endcsname{13}
\expandafter\def\csname bal:dubrovnik-150:ceresEnd\endcsname{convergence}
\expandafter\def\csname bal:ladybug-1235:web\endcsname{34}
\expandafter\def\csname bal:ladybug-1235:ceres\endcsname{36}
\expandafter\def\csname bal:ladybug-1235:cost\endcsname{$-0.023$\,\%}
\expandafter\def\csname bal:ladybug-1235:ceresIters\endcsname{38}
\expandafter\def\csname bal:ladybug-1235:ceresEnd\endcsname{convergence}
\expandafter\def\csname bal:ladybug-1266:web\endcsname{44}
\expandafter\def\csname bal:ladybug-1266:ceres\endcsname{39}
\expandafter\def\csname bal:ladybug-1266:cost\endcsname{$-0.070$\,\%}
\expandafter\def\csname bal:ladybug-1266:ceresIters\endcsname{40}
\expandafter\def\csname bal:ladybug-1266:ceresEnd\endcsname{convergence}
\expandafter\def\csname bal:dubrovnik-161:web\endcsname{9}
\expandafter\def\csname bal:dubrovnik-161:ceres\endcsname{13}
\expandafter\def\csname bal:dubrovnik-161:cost\endcsname{$-0.016$\,\%}
\expandafter\def\csname bal:dubrovnik-161:ceresIters\endcsname{35}
\expandafter\def\csname bal:dubrovnik-161:ceresEnd\endcsname{convergence}
\expandafter\def\csname bal:ladybug-1340:web\endcsname{76}
\expandafter\def\csname bal:ladybug-1340:ceres\endcsname{39}
\expandafter\def\csname bal:ladybug-1340:cost\endcsname{$-0.011$\,\%}
\expandafter\def\csname bal:ladybug-1340:ceresIters\endcsname{37}
\expandafter\def\csname bal:ladybug-1340:ceresEnd\endcsname{convergence}
\expandafter\def\csname bal:dubrovnik-173:web\endcsname{12}
\expandafter\def\csname bal:dubrovnik-173:ceres\endcsname{16}
\expandafter\def\csname bal:dubrovnik-173:cost\endcsname{$+0.024$\,\%}
\expandafter\def\csname bal:dubrovnik-173:ceresIters\endcsname{43}
\expandafter\def\csname bal:dubrovnik-173:ceresEnd\endcsname{convergence}
\expandafter\def\csname bal:ladybug-1469:web\endcsname{66}
\expandafter\def\csname bal:ladybug-1469:ceres\endcsname{48}
\expandafter\def\csname bal:ladybug-1469:cost\endcsname{$-0.14$\,\%}
\expandafter\def\csname bal:ladybug-1469:ceresIters\endcsname{33}
\expandafter\def\csname bal:ladybug-1469:ceresEnd\endcsname{convergence}
\expandafter\def\csname bal:ladybug-1514:web\endcsname{53}
\expandafter\def\csname bal:ladybug-1514:ceres\endcsname{71}
\expandafter\def\csname bal:ladybug-1514:cost\endcsname{$-0.019$\,\%}
\expandafter\def\csname bal:ladybug-1514:ceresIters\endcsname{52}
\expandafter\def\csname bal:ladybug-1514:ceresEnd\endcsname{convergence}
\expandafter\def\csname bal:ladybug-1587:web\endcsname{68}
\expandafter\def\csname bal:ladybug-1587:ceres\endcsname{106}
\expandafter\def\csname bal:ladybug-1587:cost\endcsname{$+0.13$\,\%}
\expandafter\def\csname bal:ladybug-1587:ceresIters\endcsname{75}
\expandafter\def\csname bal:ladybug-1587:ceresEnd\endcsname{convergence}
\expandafter\def\csname bal:dubrovnik-182:web\endcsname{13}
\expandafter\def\csname bal:dubrovnik-182:ceres\endcsname{20}
\expandafter\def\csname bal:dubrovnik-182:cost\endcsname{$+0.024$\,\%}
\expandafter\def\csname bal:dubrovnik-182:ceresIters\endcsname{49}
\expandafter\def\csname bal:dubrovnik-182:ceresEnd\endcsname{convergence}
\expandafter\def\csname bal:ladybug-1642:web\endcsname{37}
\expandafter\def\csname bal:ladybug-1642:ceres\endcsname{47}
\expandafter\def\csname bal:ladybug-1642:cost\endcsname{$-0.66$\,\%}
\expandafter\def\csname bal:ladybug-1642:ceresIters\endcsname{32}
\expandafter\def\csname bal:ladybug-1642:ceresEnd\endcsname{convergence}
\expandafter\def\csname bal:ladybug-1695:web\endcsname{70}
\expandafter\def\csname bal:ladybug-1695:ceres\endcsname{153}
\expandafter\def\csname bal:ladybug-1695:cost\endcsname{$-0.082$\,\%}
\expandafter\def\csname bal:ladybug-1695:ceresIters\endcsname{101}
\expandafter\def\csname bal:ladybug-1695:ceresEnd\endcsname{no convergence}
\expandafter\def\csname bal:ladybug-1723:web\endcsname{70}
\expandafter\def\csname bal:ladybug-1723:ceres\endcsname{38}
\expandafter\def\csname bal:ladybug-1723:cost\endcsname{$-2.6$\,\%}
\expandafter\def\csname bal:ladybug-1723:ceresIters\endcsname{24}
\expandafter\def\csname bal:ladybug-1723:ceresEnd\endcsname{convergence}
\expandafter\def\csname bal:dubrovnik-202:web\endcsname{14}
\expandafter\def\csname bal:dubrovnik-202:ceres\endcsname{25}
\expandafter\def\csname bal:dubrovnik-202:cost\endcsname{$+0.24$\,\%}
\expandafter\def\csname bal:dubrovnik-202:ceresIters\endcsname{58}
\expandafter\def\csname bal:dubrovnik-202:ceresEnd\endcsname{convergence}
\expandafter\def\csname bal:dubrovnik-237:web\endcsname{25}
\expandafter\def\csname bal:dubrovnik-237:ceres\endcsname{47}
\expandafter\def\csname bal:dubrovnik-237:cost\endcsname{$-0.048$\,\%}
\expandafter\def\csname bal:dubrovnik-237:ceresIters\endcsname{101}
\expandafter\def\csname bal:dubrovnik-237:ceresEnd\endcsname{no convergence}
\expandafter\def\csname bal:dubrovnik-253:web\endcsname{36}
\expandafter\def\csname bal:dubrovnik-253:ceres\endcsname{38}
\expandafter\def\csname bal:dubrovnik-253:cost\endcsname{$+0.0069$\,\%}
\expandafter\def\csname bal:dubrovnik-253:ceresIters\endcsname{71}
\expandafter\def\csname bal:dubrovnik-253:ceresEnd\endcsname{convergence}
\expandafter\def\csname bal:dubrovnik-262:web\endcsname{15}
\expandafter\def\csname bal:dubrovnik-262:ceres\endcsname{41}
\expandafter\def\csname bal:dubrovnik-262:cost\endcsname{$+0.69$\,\%}
\expandafter\def\csname bal:dubrovnik-262:ceresIters\endcsname{59}
\expandafter\def\csname bal:dubrovnik-262:ceresEnd\endcsname{convergence}
\expandafter\def\csname bal:dubrovnik-273:web\endcsname{10}
\expandafter\def\csname bal:dubrovnik-273:ceres\endcsname{35}
\expandafter\def\csname bal:dubrovnik-273:cost\endcsname{$+0.70$\,\%}
\expandafter\def\csname bal:dubrovnik-273:ceresIters\endcsname{66}
\expandafter\def\csname bal:dubrovnik-273:ceresEnd\endcsname{convergence}
\expandafter\def\csname bal:dubrovnik-287:web\endcsname{11}
\expandafter\def\csname bal:dubrovnik-287:ceres\endcsname{16}
\expandafter\def\csname bal:dubrovnik-287:cost\endcsname{$+0.00072$\,\%}
\expandafter\def\csname bal:dubrovnik-287:ceresIters\endcsname{25}
\expandafter\def\csname bal:dubrovnik-287:ceresEnd\endcsname{convergence}
\expandafter\def\csname bal:dubrovnik-308:web\endcsname{10}
\expandafter\def\csname bal:dubrovnik-308:ceres\endcsname{10}
\expandafter\def\csname bal:dubrovnik-308:cost\endcsname{$-0.00016$\,\%}
\expandafter\def\csname bal:dubrovnik-308:ceresIters\endcsname{12}
\expandafter\def\csname bal:dubrovnik-308:ceresEnd\endcsname{convergence}
\expandafter\def\csname bal:venice-245:web\endcsname{40}
\expandafter\def\csname bal:venice-245:ceres\endcsname{17}
\expandafter\def\csname bal:venice-245:cost\endcsname{$-1.5$\,\%}
\expandafter\def\csname bal:venice-245:ceresIters\endcsname{24}
\expandafter\def\csname bal:venice-245:ceresEnd\endcsname{convergence}
\expandafter\def\csname bal:dubrovnik-356:web\endcsname{12}
\expandafter\def\csname bal:dubrovnik-356:ceres\endcsname{13}
\expandafter\def\csname bal:dubrovnik-356:cost\endcsname{$+0.00005$\,\%}
\expandafter\def\csname bal:dubrovnik-356:ceresIters\endcsname{13}
\expandafter\def\csname bal:dubrovnik-356:ceresEnd\endcsname{convergence}
\expandafter\def\csname bal:final-3068:web\endcsname{570}
\expandafter\def\csname bal:final-3068:ceres\endcsname{129}
\expandafter\def\csname bal:final-3068:cost\endcsname{$-9.2$\,\%}
\expandafter\def\csname bal:final-3068:ceresIters\endcsname{13}
\expandafter\def\csname bal:final-3068:ceresEnd\endcsname{convergence}
\expandafter\def\csname bal:final-961:web\endcsname{203}
\expandafter\def\csname bal:final-961:ceres\endcsname{205}
\expandafter\def\csname bal:final-961:cost\endcsname{$-0.029$\,\%}
\expandafter\def\csname bal:final-961:ceresIters\endcsname{32}
\expandafter\def\csname bal:final-961:ceresEnd\endcsname{convergence}
\expandafter\def\csname bal:venice-427:web\endcsname{15}
\expandafter\def\csname bal:venice-427:ceres\endcsname{21}
\expandafter\def\csname bal:venice-427:cost\endcsname{$-0.046$\,\%}
\expandafter\def\csname bal:venice-427:ceresIters\endcsname{14}
\expandafter\def\csname bal:venice-427:ceresEnd\endcsname{convergence}
\expandafter\def\csname bal:final-871:web\endcsname{79}
\expandafter\def\csname bal:final-871:ceres\endcsname{173}
\expandafter\def\csname bal:final-871:cost\endcsname{$-0.019$\,\%}
\expandafter\def\csname bal:final-871:ceresIters\endcsname{64}
\expandafter\def\csname bal:final-871:ceresEnd\endcsname{convergence}
\expandafter\def\csname bal:venice-744:web\endcsname{112}
\expandafter\def\csname bal:venice-744:ceres\endcsname{109}
\expandafter\def\csname bal:venice-744:cost\endcsname{$+0.0027$\,\%}
\expandafter\def\csname bal:venice-744:ceresIters\endcsname{51}
\expandafter\def\csname bal:venice-744:ceresEnd\endcsname{convergence}
\expandafter\def\csname bal:venice-951:web\endcsname{152}
\expandafter\def\csname bal:venice-951:ceres\endcsname{40}
\expandafter\def\csname bal:venice-951:cost\endcsname{$-98$\,\%}
\expandafter\def\csname bal:venice-951:ceresIters\endcsname{6}
\expandafter\def\csname bal:venice-951:ceresEnd\endcsname{convergence}
\expandafter\def\csname bal:venice-1102:web\endcsname{195}
\expandafter\def\csname bal:venice-1102:ceres\endcsname{112}
\expandafter\def\csname bal:venice-1102:cost\endcsname{$-2.7$\,\%}
\expandafter\def\csname bal:venice-1102:ceresIters\endcsname{28}
\expandafter\def\csname bal:venice-1102:ceresEnd\endcsname{convergence}
\expandafter\def\csname bal:venice-1158:web\endcsname{162}
\expandafter\def\csname bal:venice-1158:ceres\endcsname{73}
\expandafter\def\csname bal:venice-1158:cost\endcsname{$-0.024$\,\%}
\expandafter\def\csname bal:venice-1158:ceresIters\endcsname{14}
\expandafter\def\csname bal:venice-1158:ceresEnd\endcsname{convergence}
\expandafter\def\csname bal:venice-1184:web\endcsname{169}
\expandafter\def\csname bal:venice-1184:ceres\endcsname{79}
\expandafter\def\csname bal:venice-1184:cost\endcsname{$-2.4$\,\%}
\expandafter\def\csname bal:venice-1184:ceresIters\endcsname{17}
\expandafter\def\csname bal:venice-1184:ceresEnd\endcsname{convergence}
\expandafter\def\csname bal:venice-1238:web\endcsname{105}
\expandafter\def\csname bal:venice-1238:ceres\endcsname{75}
\expandafter\def\csname bal:venice-1238:cost\endcsname{$+0.14$\,\%}
\expandafter\def\csname bal:venice-1238:ceresIters\endcsname{14}
\expandafter\def\csname bal:venice-1238:ceresEnd\endcsname{convergence}
\expandafter\def\csname bal:venice-1288:web\endcsname{144}
\expandafter\def\csname bal:venice-1288:ceres\endcsname{68}
\expandafter\def\csname bal:venice-1288:cost\endcsname{$-0.075$\,\%}
\expandafter\def\csname bal:venice-1288:ceresIters\endcsname{12}
\expandafter\def\csname bal:venice-1288:ceresEnd\endcsname{convergence}
\expandafter\def\csname bal:venice-1350:web\endcsname{120}
\expandafter\def\csname bal:venice-1350:ceres\endcsname{66}
\expandafter\def\csname bal:venice-1350:cost\endcsname{$-0.18$\,\%}
\expandafter\def\csname bal:venice-1350:ceresIters\endcsname{10}
\expandafter\def\csname bal:venice-1350:ceresEnd\endcsname{convergence}
\expandafter\def\csname bal:venice-1408:web\endcsname{87}
\expandafter\def\csname bal:venice-1408:ceres\endcsname{64}
\expandafter\def\csname bal:venice-1408:cost\endcsname{$-0.38$\,\%}
\expandafter\def\csname bal:venice-1408:ceresIters\endcsname{9}
\expandafter\def\csname bal:venice-1408:ceresEnd\endcsname{convergence}
\expandafter\def\csname bal:venice-1425:web\endcsname{112}
\expandafter\def\csname bal:venice-1425:ceres\endcsname{72}
\expandafter\def\csname bal:venice-1425:cost\endcsname{$+0.16$\,\%}
\expandafter\def\csname bal:venice-1425:ceresIters\endcsname{11}
\expandafter\def\csname bal:venice-1425:ceresEnd\endcsname{convergence}
\expandafter\def\csname bal:venice-1473:web\endcsname{127}
\expandafter\def\csname bal:venice-1473:ceres\endcsname{91}
\expandafter\def\csname bal:venice-1473:cost\endcsname{$+0.092$\,\%}
\expandafter\def\csname bal:venice-1473:ceresIters\endcsname{16}
\expandafter\def\csname bal:venice-1473:ceresEnd\endcsname{convergence}
\expandafter\def\csname bal:venice-1490:web\endcsname{117}
\expandafter\def\csname bal:venice-1490:ceres\endcsname{70}
\expandafter\def\csname bal:venice-1490:cost\endcsname{$-0.10$\,\%}
\expandafter\def\csname bal:venice-1490:ceresIters\endcsname{10}
\expandafter\def\csname bal:venice-1490:ceresEnd\endcsname{convergence}
\expandafter\def\csname bal:venice-1521:web\endcsname{130}
\expandafter\def\csname bal:venice-1521:ceres\endcsname{105}
\expandafter\def\csname bal:venice-1521:cost\endcsname{$+0.097$\,\%}
\expandafter\def\csname bal:venice-1521:ceresIters\endcsname{19}
\expandafter\def\csname bal:venice-1521:ceresEnd\endcsname{convergence}
\expandafter\def\csname bal:venice-1544:web\endcsname{142}
\expandafter\def\csname bal:venice-1544:ceres\endcsname{99}
\expandafter\def\csname bal:venice-1544:cost\endcsname{$+0.13$\,\%}
\expandafter\def\csname bal:venice-1544:ceresIters\endcsname{18}
\expandafter\def\csname bal:venice-1544:ceresEnd\endcsname{convergence}
\expandafter\def\csname bal:venice-1638:web\endcsname{605}
\expandafter\def\csname bal:venice-1638:ceres\endcsname{68}
\expandafter\def\csname bal:venice-1638:cost\endcsname{$-32$\,\%}
\expandafter\def\csname bal:venice-1638:ceresIters\endcsname{9}
\expandafter\def\csname bal:venice-1638:ceresEnd\endcsname{convergence}
\expandafter\def\csname bal:venice-1682:web\endcsname{264}
\expandafter\def\csname bal:venice-1682:ceres\endcsname{184}
\expandafter\def\csname bal:venice-1682:cost\endcsname{$+0.26$\,\%}
\expandafter\def\csname bal:venice-1682:ceresIters\endcsname{38}
\expandafter\def\csname bal:venice-1682:ceresEnd\endcsname{convergence}
\expandafter\def\csname bal:venice-1684:web\endcsname{260}
\expandafter\def\csname bal:venice-1684:ceres\endcsname{128}
\expandafter\def\csname bal:venice-1684:cost\endcsname{$+0.18$\,\%}
\expandafter\def\csname bal:venice-1684:ceresIters\endcsname{23}
\expandafter\def\csname bal:venice-1684:ceresEnd\endcsname{convergence}
\expandafter\def\csname bal:venice-1681:web\endcsname{452}
\expandafter\def\csname bal:venice-1681:ceres\endcsname{163}
\expandafter\def\csname bal:venice-1681:cost\endcsname{$-0.83$\,\%}
\expandafter\def\csname bal:venice-1681:ceresIters\endcsname{33}
\expandafter\def\csname bal:venice-1681:ceresEnd\endcsname{convergence}
\expandafter\def\csname bal:venice-1696:web\endcsname{260}
\expandafter\def\csname bal:venice-1696:ceres\endcsname{135}
\expandafter\def\csname bal:venice-1696:cost\endcsname{$+0.40$\,\%}
\expandafter\def\csname bal:venice-1696:ceresIters\endcsname{25}
\expandafter\def\csname bal:venice-1696:ceresEnd\endcsname{convergence}
\expandafter\def\csname bal:venice-1695:web\endcsname{250}
\expandafter\def\csname bal:venice-1695:ceres\endcsname{147}
\expandafter\def\csname bal:venice-1695:cost\endcsname{$+0.079$\,\%}
\expandafter\def\csname bal:venice-1695:ceresIters\endcsname{27}
\expandafter\def\csname bal:venice-1695:ceresEnd\endcsname{convergence}
\expandafter\def\csname bal:venice-1706:web\endcsname{336}
\expandafter\def\csname bal:venice-1706:ceres\endcsname{121}
\expandafter\def\csname bal:venice-1706:cost\endcsname{$-0.72$\,\%}
\expandafter\def\csname bal:venice-1706:ceresIters\endcsname{21}
\expandafter\def\csname bal:venice-1706:ceresEnd\endcsname{convergence}
\expandafter\def\csname bal:venice-1666:web\endcsname{618}
\expandafter\def\csname bal:venice-1666:ceres\endcsname{197}
\expandafter\def\csname bal:venice-1666:cost\endcsname{$-1.6$\,\%}
\expandafter\def\csname bal:venice-1666:ceresIters\endcsname{41}
\expandafter\def\csname bal:venice-1666:ceresEnd\endcsname{convergence}
\expandafter\def\csname bal:venice-1672:web\endcsname{112}
\expandafter\def\csname bal:venice-1672:ceres\endcsname{118}
\expandafter\def\csname bal:venice-1672:cost\endcsname{$+10$\,\%}
\expandafter\def\csname bal:venice-1672:ceresIters\endcsname{21}
\expandafter\def\csname bal:venice-1672:ceresEnd\endcsname{convergence}
\expandafter\def\csname bal:venice-1776:web\endcsname{629}
\expandafter\def\csname bal:venice-1776:ceres\endcsname{85}
\expandafter\def\csname bal:venice-1776:cost\endcsname{$-1.0$\,\%}
\expandafter\def\csname bal:venice-1776:ceresIters\endcsname{12}
\expandafter\def\csname bal:venice-1776:ceresEnd\endcsname{convergence}
\expandafter\def\csname bal:venice-1778:web\endcsname{628}
\expandafter\def\csname bal:venice-1778:ceres\endcsname{88}
\expandafter\def\csname bal:venice-1778:cost\endcsname{$-0.95$\,\%}
\expandafter\def\csname bal:venice-1778:ceresIters\endcsname{13}
\expandafter\def\csname bal:venice-1778:ceresEnd\endcsname{convergence}
\expandafter\def\csname bal:final-1936:web\endcsname{90}
\expandafter\def\csname bal:final-1936:ceres\endcsname{333}
\expandafter\def\csname bal:final-1936:cost\endcsname{$-0.00008$\,\%}
\expandafter\def\csname bal:final-1936:ceresIters\endcsname{10}
\expandafter\def\csname bal:final-1936:ceresEnd\endcsname{convergence}
\expandafter\def\csname bal:final-4585:web\endcsname{629}
\expandafter\def\csname bal:final-4585:ceres\endcsname{976}
\expandafter\def\csname bal:final-4585:cost\endcsname{$-0.54$\,\%}
\expandafter\def\csname bal:final-4585:ceresIters\endcsname{33}
\expandafter\def\csname bal:final-4585:ceresEnd\endcsname{convergence}
\expandafter\def\csname bal:final-13682:web\endcsname{3,214}
\expandafter\def\csname bal:final-13682:ceres\endcsname{668}
\expandafter\def\csname bal:final-13682:cost\endcsname{$-98$\,\%}
\expandafter\def\csname bal:final-13682:ceresIters\endcsname{1}
\expandafter\def\csname bal:final-13682:ceresEnd\endcsname{failure}
\newcommand{\balCeresStopped}{on final-13682 it reported a failure after one iteration, on final-3068 it reported convergence after thirteen iterations at 1.1 times \websfm's cost, on venice-1638 it reported convergence after nine iterations at 1.5 times \websfm's cost and on venice-951 it reported convergence after six iterations at 60 times \websfm's cost}
}{%
  \newcommand{\balFinished}{95 of the 98}\newcommand{\balWithinOne}{84}%
  \newcommand{\balCostMedian}{$+0.00004$\,\%}\newcommand{\balTimeMedian}{1.4}%
  \newcommand{\balTimeSmall}{1.1}\newcommand{\balTimeLarge}{2.3}%
  \newcommand{\balCeresStopped}{\textcolor{red}{[balCeresStopped?]}}}
\newcommand{\bal}[2]{\ifcsname bal:#1:#2\endcsname\csname bal:#1:#2\endcsname\else
  \textcolor{red}{[bal #1 #2?]}\fi}

\title{\websfm: photogrammetry in a browser tab}
\author{Felix Dahle\\ \small Department of Geoscience and Remote Sensing\\ \small Delft University of Technology,
Delft, The Netherlands\\ \small ORCID \href{https://orcid.org/0000-0001-6706-7099}{0000-0001-6706-7099}}
\date{}

\begin{document}
\maketitle

\begin{abstract}
Structure-from-Motion and multi-view stereo software asks its users to install a desktop
application or to upload their images to a server. We present \websfm, an open-source
photogrammetric pipeline that runs entirely in a web browser, from photographs to
georeferenced dense point clouds, digital elevation models, orthophotos and textured
meshes, with nothing installed and nothing uploaded. Its kernels are written in
Rust, compiled to WebAssembly and run in parallel web workers, using the graphics card
through WebGPU. We compare it with COLMAP, Agisoft Metashape
and OpenDroneMap on the same machine and images, against laser-scanned ground truth,
RTK camera positions, surveyed checkpoints, airborne LiDAR and ground control on scanned
historical film. On ETH3D, its camera errors are up to
\rn{eth3d.behindMax}{1.1}\,mm larger than Metashape's and smaller than COLMAP's, repeating
within \rn{eth3d.webSpread}{0.03}\,mm between runs; its dense clouds lead Metashape's
on low-texture interiors and trail them on most open outdoor scenes. Out of the box, it completes the whole
pipeline on a drone block faster than Metashape and OpenDroneMap, with a
smaller mesh and a coarser orthophoto, and processes 1,940 photographs in one browser tab. We describe how the
pipeline works within the browser's limits. \websfm~\version{} is available at
\url{https://websfm.app/v/\version/}.
\end{abstract}


\section{Introduction}

Image-based 3D reconstruction from overlapping photographs, structure from motion
followed by dense multi-view stereo, has become a standard tool well beyond
photogrammetry itself: in geomorphology, glaciology, archaeology, heritage
documentation and forestry, among others \citep{westoby2012sfm}. The software that
does it comes in three kinds. Commercial desktop packages such as Agisoft Metashape
\citep{agisoft2025metashape} and Pix4D are the most widely used in practice. Open-source
pipelines such as COLMAP \citep{schonberger2016,schonberger2016b}, OpenMVG and OpenMVS
\citep{moulon2016openmvg,cernea2020openmvs}, Meshroom \citep{griwodz2021alicevision}
and OpenDroneMap \citep{odm2020} are the reference in research. And cloud services
process uploaded images on a server.

Each kind asks something of its user before the first result. Desktop software must be
installed, which a managed computer may not allow, and the fastest paths often require
a CUDA graphics card. Commercial licences cost money that students and many institutions
do not have. Cloud processing needs the images uploaded: slow for gigabytes over a field
connection, and not allowed for images that are confidential or of people and private
property. Even web front ends such as WebODM run the
reconstruction on a server that someone has to install and maintain.

At the same time, the web browser has become a capable computing platform. WebAssembly
\citep{haas2017wasm} runs compiled code at a speed close to native, with threads and
SIMD instructions; WebGPU \citep{w3c2025webgpu} gives general-purpose access to the
graphics card; and the Origin Private File System gives a web page fast local storage
of many gigabytes. Together they make it possible, in principle, to run a complete
photogrammetric pipeline inside a browser tab: nothing to install, one link to share,
and no photographs or results uploaded anywhere. Recent browser ports of COLMAP's sparse reconstruction and the first
browser systems with dense reconstruction show that interest is growing (Section~2), but
to our knowledge none yet builds DEMs and orthophotos with ground control, and none has
been measured against real reference data.

This paper asks whether a complete photogrammetric workflow can run in a web browser
while keeping the accuracy, completeness and processing time that practical
photogrammetric work needs, and where it falls short. It presents \websfm, an open-source
photogrammetric pipeline that runs entirely in the browser, on the user's machine, and
evaluates it against COLMAP, Metashape and OpenDroneMap (ODM) on the same machine, and
against independent reference data. Its contributions are:
\begin{enumerate}
  \item A complete pipeline that runs client-side in the browser, rather than a web
        front end to processing on a server, from photographs to georeferenced dense
        point clouds, digital elevation models (DEMs), orthophotos and textured meshes,
        including ground control, RTK camera positions, self-calibration and a quality
        report (Section~\ref{sec:system}).
  \item A description of what the browser demands, and the design that works within it:
        memory budgets under the 4\,GiB address space of 32-bit WebAssembly, a bundle
        adjustment that switches to an implicit solver when the direct one would not
        fit, and GPU and CPU paths with the same mathematics
        (Section~\ref{sec:browser}).
  \item An evaluation on four kinds of image block (close range outdoors, indoor scenes
        with little texture, drone surveys, and scanned historical aerial film) against
        ground truth, on development sets and on sets held out from development, with
        the weak results reported beside the strong ones (Sections~\ref{sec:setup}
        and~\ref{sec:results}).
  \item The software, its benchmark scripts and the raw results of the evaluation,
        archived with a DOI (Section~\ref{sec:availability}).
\end{enumerate}

\section{Related work}

\paragraph{Open photogrammetric pipelines.}
COLMAP \citep{schonberger2016,schonberger2016b} established the incremental SfM and
PatchMatch MVS pipeline that most later work, including \websfm, follows; GLOMAP
\citep{pan2024glomap} replaces its incremental reconstruction with a global one.
OpenMVG and OpenMVS \citep{moulon2016openmvg,cernea2020openmvs} and AliceVision's
Meshroom \citep{griwodz2021alicevision} offer similar pipelines with different
components, and OpenDroneMap \citep{odm2020} wraps such components into a complete
pipeline for drone surveys, with WebODM as a web front end to a processing server.
All of them run as native programs.

\paragraph{Comparisons of photogrammetric software.}
Several studies have compared such pipelines with each other and with commercial
packages. \citet{remondino2017critical} compared commercial packages on large
image sets against ground truth; \citet{bianco2018evaluating} evaluated SfM pipelines on
synthetic image sets with exact ground truth and on real ones; \citet{stathopoulou2019open}
compared COLMAP, OpenMVG with OpenMVS, and AliceVision against ground truth; and \citet{jiang2020efficient}
reviewed efficient SfM for large-scale UAV image sets and compared six SfM software
packages on their orientation. Benchmarks such as
ETH3D \citep{schoeps2017eth3d} and Tanks and Temples \citep{knapitsch2017tanks} score
reconstructions against laser scans. Our evaluation follows the same pattern, tools on
the same images against reference data, for a pipeline that runs in the browser.

\paragraph{Photogrammetry on the web.}
Most web-based reconstruction services run on a server: the browser uploads the
images and shows the result. WebODM is a web front end to an ODM processing node, and
\citet{dietz2022web} built a web service for non-professionals on AliceVision, running
on cloud GPU instances. Their reconstruction itself is native code, as in the
established pipelines.

Reconstruction inside the browser has been attempted several times, and the attempts
are recent or small. An early JavaScript project, web-sfm \citep{xupu2015websfm}, had
modules for SIFT, matching, registration and multi-view stereo, but was last changed in
2015 and has, as far as we could find, no published evaluation. Two recent ports
compile COLMAP to WebAssembly: colmap-wasm \citep{obraia2026colmapwasm} runs SIFT,
geometric verification and COLMAP's global mapper in the browser, with exact SIFT
matching on WebGPU, and OfflineTools' COLMAP port \citep{spring2026offlinetools} runs
detection, matching and sparse reconstruction, with dense reconstruction not yet
available \citep{beier2026colmapbrowser}. Both stop at a sparse model and report speed
against native COLMAP, not accuracy against reference data. Spatial Scan
\citep{spatialscan2026} reconstructs coloured point clouds from up to 32 photographs
with OpenCV compiled to WebAssembly, without a global bundle adjustment, and states
that it does not aim at measurement-grade results. 3D Scan \citep{moser2026scan}, a web
app for phones, matches SIFT features and runs PatchMatch stereo on WebGPU after an
incremental SfM, scales and orients its model from the phone's motion sensors and GPS,
and produces meshes and Gaussian splats; it has no ground control, DEMs or orthophotos,
and is evaluated on rendered scenes only. Splat.js \citep{khan2026splatjs} runs SIFT,
incremental SfM and bundle adjustment on WebGPU to train Gaussian splats and compares its
poses with COLMAP's, and colmap-rust \citep{brubaker2026colmaprust}, a Rust port of COLMAP
for WebGPU, is at an early stage. Brush \citep{brussee2024brush} and
Frankensplat \citep{beier2026frankensplat} train Gaussian splats on WebGPU from COLMAP's poses.

We do not claim the first structure from motion in a browser. To our knowledge,
\websfm{} is the first pipeline running client-side in a browser that builds DEMs and
orthophotos from its own dense reconstruction and takes ground control points and RTK
camera positions into the bundle adjustment as weighted observations, and the first such
pipeline whose accuracy has been measured against independent real-world reference data
and established software.

\section{The system}\label{sec:system}

\subsection{Overview}

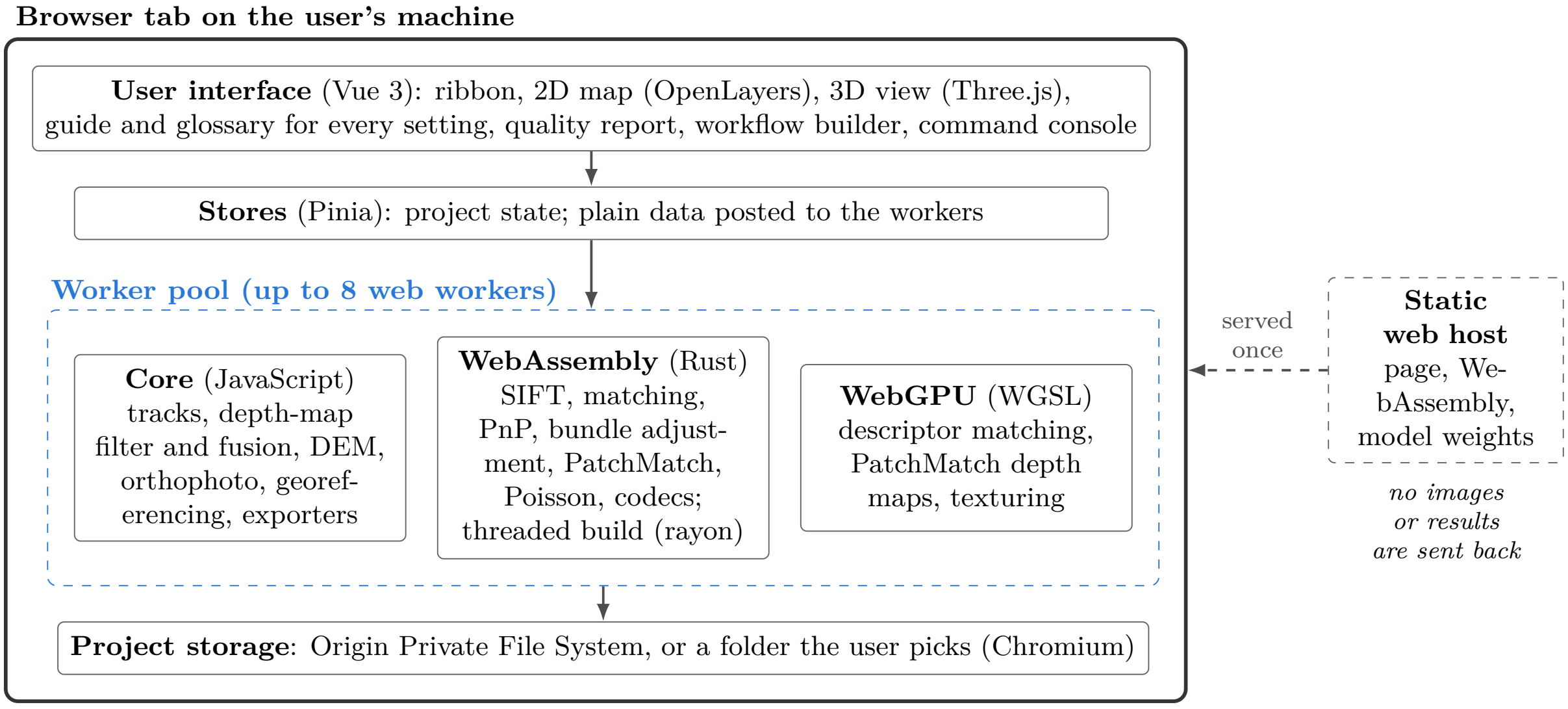
\begin{figure}[tbp]
  \centering
  \resizebox{\linewidth}{!}{\begin{tikzpicture}[
  font=\footnotesize,
  box/.style={draw=black!60, rounded corners=2pt, align=center, inner sep=4pt, fill=white},
  layer/.style={box, minimum width=118mm},
  unit/.style={box, minimum width=37mm, minimum height=19mm, text width=35mm},
  arr/.style={-{Latex[length=2mm]}, black!70, thick},
]
  \node[layer] (ui) {\textbf{User interface} (Vue 3): ribbon, 2D map (OpenLayers), 3D view (Three.js),\\
    guide and glossary for every setting, quality report, workflow builder, command console};
  \node[layer, below=4mm of ui] (st) {\textbf{Stores} (Pinia): project state; plain data posted to the workers};
  \node[unit, below=13mm of st.south west, anchor=north west] (js) {\textbf{Core} (JavaScript)\\
    tracks, depth-map filter and fusion, DEM, orthophoto, georeferencing, exporters};
  \node[unit, right=3.5mm of js] (wasm) {\textbf{WebAssembly} (Rust)\\
    SIFT, matching, PnP, bundle adjustment, PatchMatch, Poisson, codecs; threaded build (rayon)};
  \node[unit, right=3.5mm of wasm] (gpu) {\textbf{WebGPU} (WGSL)\\
    descriptor matching, PatchMatch depth maps, texturing};
  \begin{scope}[on background layer]
    \node[draw=cWeb, dashed, rounded corners=3pt, fit=(js)(wasm)(gpu), inner sep=3mm,
          label={[anchor=south west, font=\footnotesize\bfseries, text=cWeb, inner sep=1pt]north west:Worker pool (up to 8 web workers)}] (pool) {};
  \end{scope}
  \node[layer, below=4mm of pool] (fs) {\textbf{Project storage}: Origin Private File System, or a folder the user picks (Chromium)};
  \begin{scope}[on background layer]
    \node[draw=black!80, very thick, rounded corners=4pt, fit=(ui)(fs)(pool), inner sep=3mm,
          label={[anchor=south west, font=\footnotesize\bfseries]north west:Browser tab on the user's machine}] (tab) {};
  \end{scope}
  \draw[arr] (ui) -- (st);
  \draw[arr] (st) -- (pool.north -| st);
  \draw[arr] (pool) -- (fs);
  \node[box, right=16mm of tab.east, anchor=west, text width=24mm, dashed] (srv) {\textbf{Static web host}\\ page, WebAssembly, model weights};
  \draw[arr, dashed] (srv.west) -- node[above, font=\scriptsize, align=center]{served\\once} (tab.east |- srv.west);
  \node[below=1mm of srv, text width=24mm, align=center, font=\scriptsize\itshape] {no images or results are sent back};
\end{tikzpicture}}
  \caption{Architecture of \websfm. The page and its code are served once by a static
  host; all computation then runs in the browser tab. Neither the photographs nor the
  results are uploaded; the optional network requests are listed in
  Section~\ref{sec:browser}. Drawn with AI assistance (Section~\ref{sec:ai}).}
  \label{fig:architecture}
\end{figure}

\websfm{} is a static web application with no server-side computation: the page is
served once, and everything after runs on the user's machine
(Figure~\ref{fig:architecture}). A Vue user interface drives a pool of web workers
(up to eight, one fewer than the logical cores). The innermost kernels are written in
Rust and compiled to WebAssembly: SIFT detection, descriptor matching and geometric
verification, pose estimation, bundle adjustment, PatchMatch stereo, screened Poisson
meshing, and the TIFF and LAZ codecs. Matching and PatchMatch also have WebGPU kernels
written in WGSL. The rest of the computation (track building, depth-map filtering and
fusion, DEMs, orthophotos, georeferencing, exporters) is plain JavaScript in a module
that has no access to the user interface or storage, so the same code runs in a worker
and in the unit tests under Node.js. Projects are stored in the browser's Origin
Private File System or, in Chromium-based browsers, in a folder the user picks.

\subsection{Pipeline}

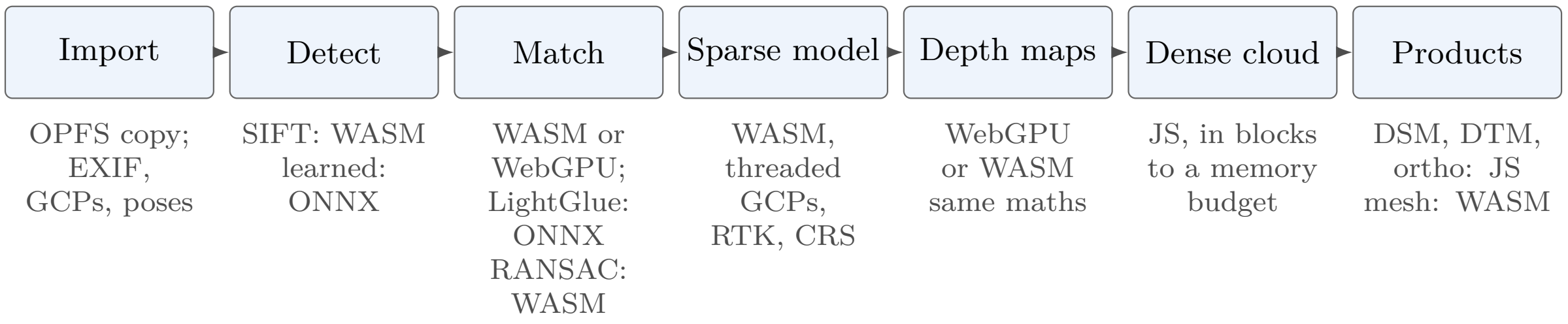
\begin{figure}[tbp]
  \centering
  \resizebox{\linewidth}{!}{\begin{tikzpicture}[
  font=\footnotesize,
  st/.style={draw=black!60, rounded corners=2pt, fill=cWeb!8, minimum height=9mm, text width=19mm, align=center, inner sep=2pt},
  tag/.style={font=\scriptsize, text width=19mm, align=center, text=black!70},
  arr/.style={-{Latex[length=1.6mm]}, black!70},
]
  \foreach \i/\name/\where [count=\n] in {
      0/Import/{OPFS copy; EXIF, GCPs, poses},
      1/Detect/{SIFT: WASM\\ learned: ONNX},
      2/Match/{WASM or WebGPU; LightGlue: ONNX\\ RANSAC: WASM},
      3/Sparse model/{WASM, threaded\\ GCPs, RTK, CRS},
      4/Depth maps/{WebGPU or WASM\\ same maths},
      5/Dense cloud/{JS, in blocks\\ to a memory budget},
      6/Products/{DSM, DTM, ortho: JS\\ mesh: WASM}} {
    \node[st] (s\i) at (\i*22mm, 0) {\name};
    \node[tag, below=1mm of s\i] {\where};
  }
  \foreach \a/\b in {0/1,1/2,2/3,3/4,4/5,5/6} \draw[arr] (s\a) -- (s\b);
\end{tikzpicture}}
  \caption{The processing chain and the code that runs each stage. Every stage with a
  WebGPU path also has a WebAssembly path with the same mathematics, used when the
  browser has no WebGPU. Drawn with AI assistance (Section~\ref{sec:ai}).}
  \label{fig:pipeline}
\end{figure}

The pipeline follows the incremental SfM and PatchMatch MVS tradition of COLMAP; the
methods are summarised here and documented with their parameters in the software's
METHODS document (\texttt{docs/METHODS.md} in the archived release, \citealp{dahle2026websfm}).
Figure~\ref{fig:pipeline} shows the stages and where each one runs.

\paragraph{Features and matching.} Keypoints are detected with SIFT \citep{lowe2004}, or
with a learned detector, ALIKED \citep{zhao2023}, DISK \citep{tyszkiewicz2020} or
SuperPoint \citep{detone2018}, run through ONNX Runtime Web. By default SIFT runs on the
full photo in a close-range project, with up to 40,000 keypoints, as Metashape's High
setting does; aerial and film projects detect at 2,400\,px with up to 10,000, which
holds their accuracy at a fraction of the time. Pairs are matched
exhaustively, by camera position, by capture order, or by image retrieval
\citep{arandjelovic2013}; descriptors are matched by nearest neighbour with a ratio test
or with LightGlue \citep{lindenberger2023}, and each pair is verified with a RANSAC
\citep{fischler1981} fundamental matrix.

\paragraph{Sparse reconstruction.} A seed pair is initialised from the essential matrix
\citep{nister2004}; further images are registered by P3P \citep{persson2018} in a robust
PnP loop, with tracks extended, retriangulated and merged as the model grows.
Bundle adjustment \citep{triggs2000} is Levenberg--Marquardt with a Huber loss on the
reduced camera system (Schur complement). The lens is self-calibrated with the
Brown--Conrady model \citep{brown1966} or, for fisheye lenses, Kannala--Brandt
\citep{kannala2006}. Ground control points, RTK camera positions with their stated
accuracies, and scale bars enter the bundle adjustment as weighted observations;
coordinates may be in any reference system, including polar and non-WGS84 ones.
Scanned film is supported with fiducial detection and interior orientation.

\paragraph{Dense reconstruction and products.} Per-image depth maps are computed by
PatchMatch stereo \citep{galliani2015,schonberger2016b} with adaptive checkerboard view
selection \citep{xu2019} and planar priors, filtered for consistency across views and
fused into a dense point cloud. From the cloud, \websfm{} builds DSMs and bare-earth
DTMs, true orthophotos, and screened Poisson meshes \citep{kazhdan2013} textured from
the photographs \citep{waechter2014}. What departs from the standard pipeline is mostly
what the browser forces, described next.

\subsection{Working within the browser}\label{sec:browser}

\paragraph{Memory.} A 32-bit WebAssembly module addresses at most 4\,GiB of linear
memory. The bound applies to each module, not to the tab: each worker runs its own
module, and JavaScript arrays and GPU buffers sit outside them, so a tab as a whole can
use more (\rn{mill.peak}{16.8}\,GiB at its peak on the largest block below). What it limits is the data
one computation can hold at once, such as the reduced camera system of a bundle
adjustment or one block of fusion. Every memory-heavy stage therefore works to an
explicit budget.

In the bundle adjustment, a memory model predicts the peak of the direct solve before it
is built: the reduced camera matrix twice (the assembled system and the damped copy each
Levenberg--Marquardt trial factors), the larger of the sparse Cholesky factor and the
Schur step's working buffers, and a bound per observation and per point measured with a
counting allocator on the BAL problems (at most 64\,B and 400\,B). Above 3\,GiB, three
quarters of the address space, the solver switches to preconditioned conjugate gradients
on the implicit Schur complement, as Ceres' iterative Schur solver does
\citep{agarwal2010}: only the camera blocks are assembled, the product with the reduced
matrix is formed point by point, the preconditioner is the reduced matrix's block
diagonal, and each step is truncated once the quadratic model stops decreasing
(Section~\ref{sec:ba}). Memory alone decides between the two solvers, and the buffers
are allocated once per adjustment, because a WebAssembly memory never shrinks and
allocations repeated per trial fragment it.

Depth maps are written to project storage as they are made, and fusion streams them
back, holding one reference map and one comparison map at a time. The fused result does
not depend on the order in which the voxel cells are filled, so a large cloud is fused
in slabs along the block's long axis, one slab's accumulator resident with a halo of one
cell, and gives the same cloud as a single pass. The accumulators, and a cloud larger
than 2\,GiB, live in WebAssembly memories, outside the browser's limit on a single
JavaScript array. Before fusing, a plan predicts the peak against the memory budget
less what the open project holds; where the joined cloud would not fit, the merge cell
grows by $2^{1/4}$ at a time, so every pixel still lands in a cell and the cloud stays
complete at a wider spacing. A 1,940-photo block produced \rn{mill.depthGB}{27}\,GB of depth maps and a
\rn{mill.points}{160}-million-point cloud (Section~\ref{sec:scale}) in one tab whose
peak memory stayed at \rn{mill.peak}{16.8}\,GiB.

\paragraph{Parallelism.} Independent items (images, image pairs, depth maps, tiles) are
spread over the worker pool, each worker with its share of the memory budget. Inner
loops that cannot be split that way, the bundle adjustment above all, run in a threaded
WebAssembly build (Rust with rayon over shared memory), which requires the page to be
served cross-origin isolated. Where it is not, the bundle adjustment runs on the
single-threaded build, while the worker pool still spreads independent items over the
cores.

\paragraph{The graphics card.} There is no CUDA in the browser. WebGPU compute shaders
run nearest-neighbour matching and PatchMatch stereo; where WebGPU is not available
(in some browsers and on older hardware) the same steps run on the CPU in WebAssembly,
using the same
mathematics; Section~\ref{sec:cost} compares the two paths.

\paragraph{Network use.} No photograph, intermediate result or product is sent to any
server. The page's own requests reveal less, but not nothing: basemap tiles
(OpenStreetMap by default, NASA GIBS, Esri, Mapzen terrain or a source the user enters;
they can be switched off), whose coordinates show the area viewed; coordinate-system
definitions from epsg.io for codes the bundled catalogue lacks; GitHub's list of open
issues when the user opens the problem-report dialog; and Sentinel-2 imagery and the
Copernicus DEM from public STAC catalogues, only when the user runs the tools that use
them. Model weights and geoid grids come from the site that serves the application. A
project that uses none of these contacts no other host after the page has loaded.

\paragraph{Storage and input.} A web page cannot read the user's file system freely.
Photographs are copied into the browser's private file system on import (up to 210\,s
for 500 photographs), or, in Chromium, read from a folder the user grants access to.

\subsection{Working with the software}\label{sec:ui}

\begin{figure}[tbp]
  \centering
  \begin{subfigure}[t]{\linewidth}
    \centering\includegraphics[width=0.86\linewidth]{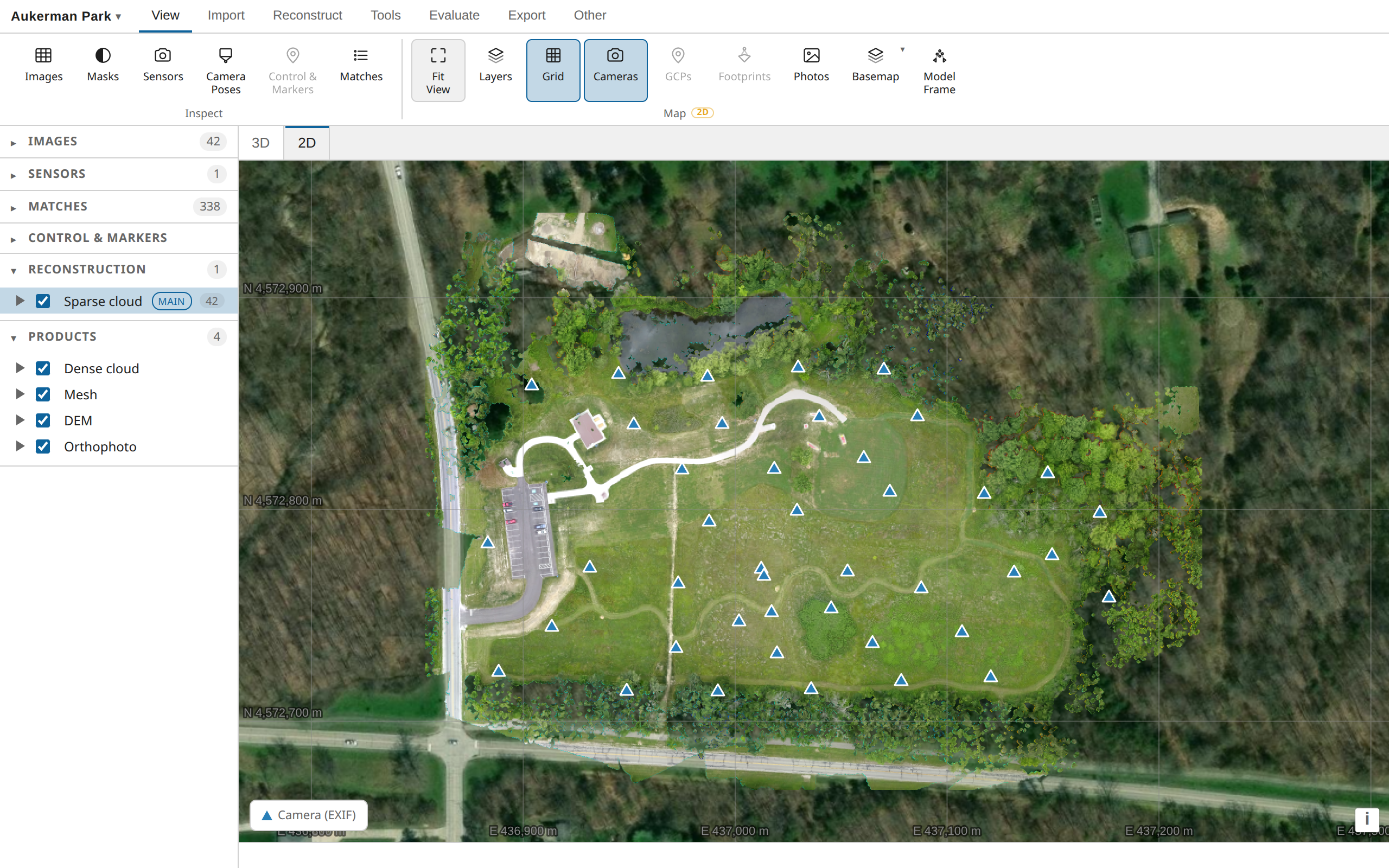}
    \caption{The main window: the ribbon in processing order, the project's layers in the
    sidebar, and the orthophoto with the camera positions on the map.}
  \end{subfigure}\\[3mm]
  \begin{subfigure}[t]{0.4767\linewidth}
    \includegraphics[width=\linewidth]{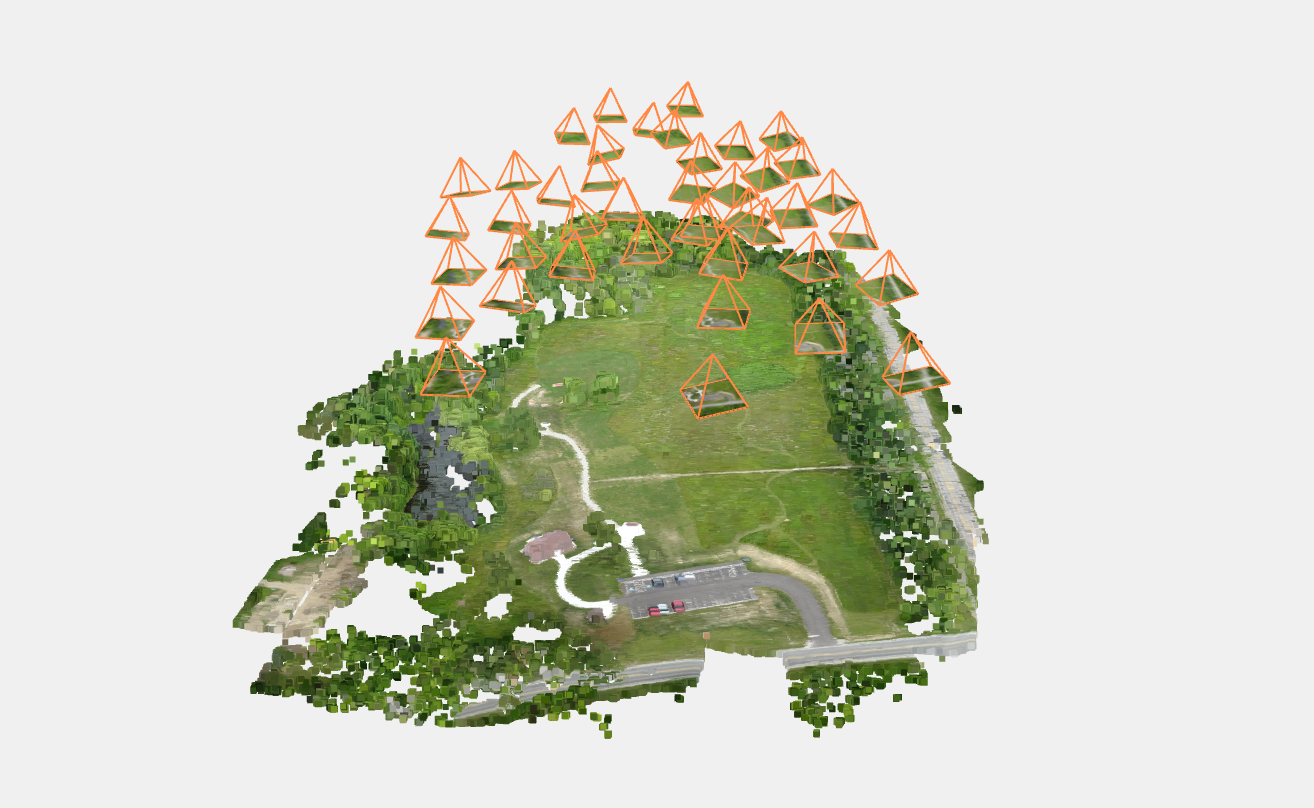}
    \caption{Dense cloud and cameras in the 3D view.}
  \end{subfigure}\hfill
  \begin{subfigure}[t]{0.5033\linewidth}
    \includegraphics[width=\linewidth,trim=0 66 0 0,clip]{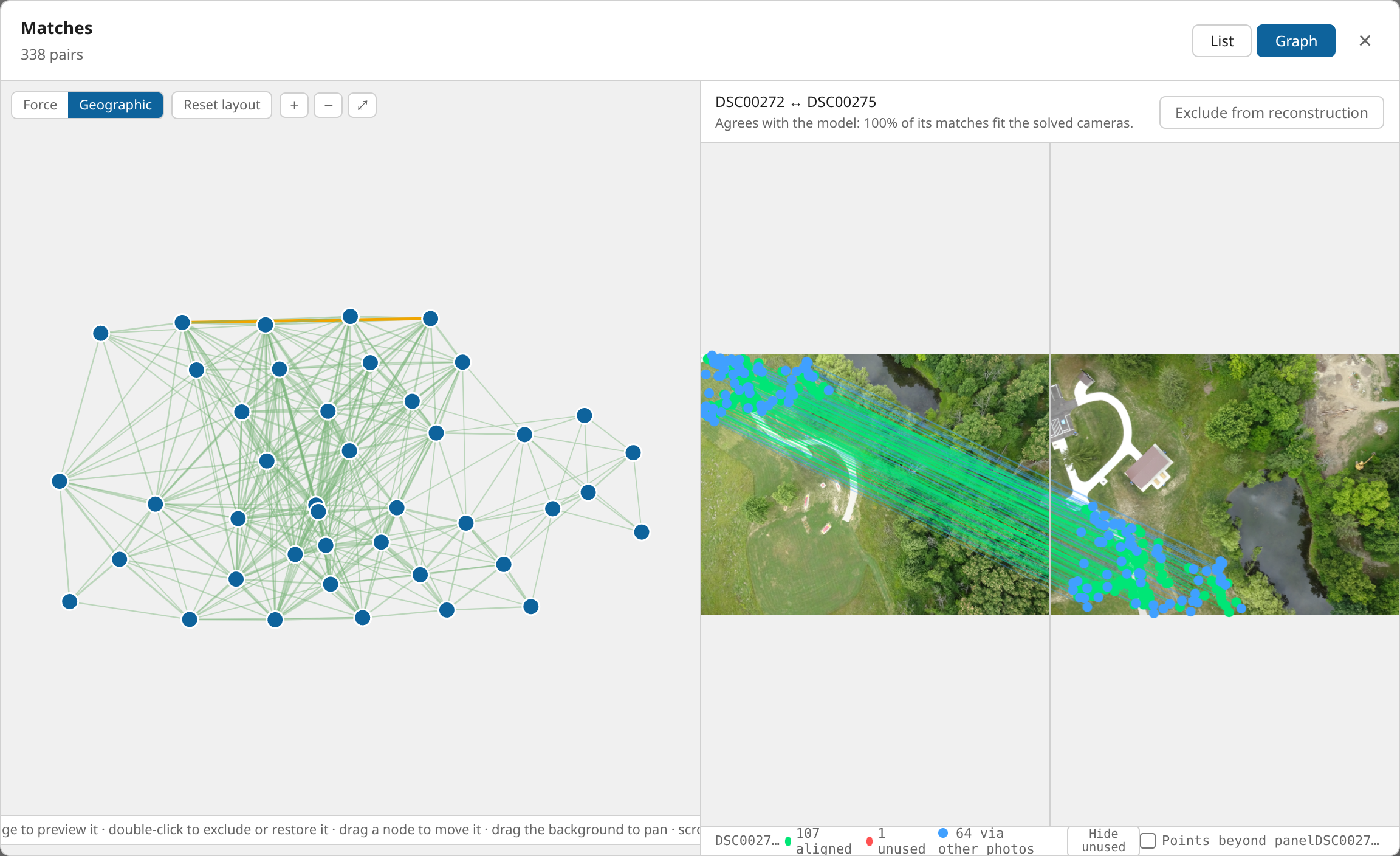}
    \caption{Match graph by camera position, and one pair's verified matches.}
  \end{subfigure}
  \caption{\websfm~\version{} on its example project (42 drone photographs of
  OpenDroneMap's Aukerman dataset, CC0). Background imagery in (a): Esri World Imagery.}
  \label{fig:ui}
\end{figure}

\websfm{} is meant to be used by people who know photogrammetry from Metashape, COLMAP
or ODM, so it keeps their stages, settings and terms (Figure~\ref{fig:ui}). The ribbon
follows the processing order: import, alignment, georeferencing, dense reconstruction,
products, evaluation and export. Each processing dialog lists its settings as numbered
steps in the order the run applies them, says before the run what each step will do
with the current project, and explains every setting on hover, with a linked glossary of
the methods and the papers they come from. A quality report summarises each stage
(registered images, reprojection error, track length, calibration, checkpoint
residuals, depth-map coverage, DEM against a reference) and names what to fix first.
Everything the mouse does can also be typed into a command console, and a workflow
builder runs the stages unattended, with quality gates between them.

\websfm{} reads and writes the formats of the established tools, so it can be one step
of a longer workflow: projects from COLMAP, Metashape, OpenSfM, OpenMVG, NVM and Bundler;
point clouds as LAS, LAZ, COPC and PLY; DEMs and orthophotos as Cloud-Optimized
GeoTIFF; meshes as glTF, OBJ and PLY, and as Cesium 3D Tiles; camera poses for NeRF and
Gaussian-splatting tools.

\subsection{Verification}\label{sec:verification}

Because the pipeline is meant to be trusted for measurement, its correctness is checked
at three levels, independently of how the code was written
(Section~\ref{sec:ai}). Unit tests check the computation against known truth,
mathematical properties and outside references; changes to how the sparse solver stores
its data must reproduce recorded results bit for bit. A regression gate runs detection,
matching and SfM on one block of each kind (close range outdoors, indoor, drone, film)
before any change to those stages is accepted. And a headless bench runs the real
application in a browser, with the same workers, WebAssembly and WebGPU code and fresh
storage for every run, against the reference data of Section~\ref{sec:setup}.

\section{Evaluation setup}\label{sec:setup}

\paragraph{Machine and software.} All runs use one Linux workstation: Intel Core
i9-10900X (10 cores, 20 threads), 64\,GB RAM and an NVIDIA Quadro RTX~5000.
\websfm~\version{} runs in Chromium through the headless bench. COLMAP~4.0.3 (CUDA),
Metashape~2.2.2 and ODM~3.6.2 (GPU Docker image) run on the same machine, one tool at
a time, at their default settings unless stated. Metashape runs through its Python
API, each run in a new project, aligning at the API's defaults: High accuracy (photos at
full size), 40,000 key points and 4,000 tie points per photo, generic preselection, and
adaptive camera model fitting off. The browser-cost runs of
Section~\ref{sec:cost} also use Firefox~159. One check in Section~\ref{sec:cost} repeats a
close-range block on a laptop: an Apple MacBook Pro with an M1 Pro (8 CPU cores, a
14-core integrated graphics card, 32\,GB memory shared by both), in Chrome~158 on
macOS~26. We did not measure other machines (Section~\ref{sec:limits}).

\paragraph{Datasets.} Table~\ref{tab:datasets} lists the image sets. They cover close
range outdoors and indoors (ETH3D, South Building), a 200° fisheye lens (FIORD), drone
surveys with RTK and surveyed ground control (the EuroSDR RPAS benchmark, UseGeo), a large
drone block (Mill19 building), and scanned historical aerial film (two HistoriX sites
and an Antarctic block).

\begin{table}[tbp]
  \centering\small
  \caption{Image sets and their licences. PD: public domain (US Government imagery).
  $^\ddagger$Images from public archives; the GCPs, masks and reference DEMs as prepared
  by HistoriX. Sets that state no licence are cited and scored only; no image of them is
  shown. The HistoriX sets' results are shown with the organisers' permission.}
  \label{tab:datasets}
  \resizebox{\linewidth}{!}{\begin{tabular}{llrlll}
    \toprule
    Set & Kind & Images & Reference & Licence & Source \\
    \midrule
    ETH3D high-res (6 scenes) & close range, in/outdoor & 14--44 & laser-scan cameras and geometry & CC BY-NC-SA 4.0 & \citet{schoeps2017eth3d} \\
    South Building & close range & 128 & COLMAP model & none stated & \citet{schonberger2016} \\
    FIORD MeetingRoom & indoor, fisheye & 106 & FIORD model & CC BY 4.0 & \citet{gunes2025fiord} \\
    EuroSDR RPAS (Wards Hill) & drone, RTK & 500 & RTK cameras, 58 checkpoints & CC BY 4.0 & \citet{mills2023eurosdr} \\
    UseGeo dataset 1 & drone, 42\,MP & 224 & reference orientations, airborne LiDAR & CC BY-NC-SA 4.0 & \citet{nex2024usegeo} \\
    Mill19 building & drone & 1,940 & PixSfM poses & none stated & \citet{turki2022meganerf} \\
    Casa Grande 1978 & aerial film & 37 & GCPs, reference DEM (lidar) & PD$^\ddagger$ & \citet{dehecq2026historix} \\
    Iceland 1980 & aerial film & 125 & GCPs, reference DEM (IslandsDEM) & CC BY 4.0$^\ddagger$ & \citet{dehecq2026historix} \\
    TMA, Rachel Glacier (1968) & aerial film & 58 & none (demonstration) & PD; REMA CC BY 4.0 & \citet{howat2022remadata} \\
    \midrule
    \multicolumn{6}{l}{\emph{Held out from development}} \\
    Strecha (6 sets) & close range & 8--30 & ground-truth cameras & none stated & \citet{strecha2008} \\
    helenenschacht & drone, RTK & 176 & RTK cameras, 5 GCPs as checkpoints & GPL-3.0 & \citet{odmhelenenschacht} \\
    Iceland 1980 KH-9 & satellite film & 4 & GCPs, reference DEM (IslandsDEM) & PD$^\ddagger$ & \citet{dehecq2026historix} \\
    \bottomrule
  \end{tabular}}
\end{table}

\paragraph{Development and held-out data.} All sets in Table~\ref{tab:datasets} not
marked as held out were used during development, for choosing defaults and finding
faults, so results on them may be optimistic. Three were held out: Strecha's six
close-range sets, a drone block with RTK (helenenschacht) and a block of declassified
KH-9 satellite film over Iceland. They were never used to choose a default or tune a
method, and are run only for a release; Section~\ref{sec:heldout} reports them.

\paragraph{Metrics.} Camera positions are compared after a seven-parameter similarity
transformation, so only the shape of the block counts, except where the block is
georeferenced by its own control (RTK, GCPs), where checkpoints and camera positions
are compared directly. Cameras more than five times the median error from their
reference are counted as off: registered, but placed wrongly enough that they are left
out of the median. Dense clouds are scored with ETH3D's F1 at 2 and 5\,cm,
and against LiDAR on flat ground. DEMs from film are compared with the reference DEM by
RMSE and the normalised median absolute deviation (NMAD).
Times are wall-clock times on the machine above; for \websfm{} they include copying
the photographs into browser storage unless stated.

\paragraph{Defaults, not equal work.} Every tool runs at its defaults, the question being
what a user gets without tuning. The defaults ask for different work (Section~\ref{sec:scale}),
so the times compare default workflows, not implementations; we did not match settings. The benchmark, scoring and
table scripts were written with AI assistance (Section~\ref{sec:ai}).

\section{Results}\label{sec:results}

\subsection{Close range and indoor scenes}

Table~\ref{tab:eth3d} gives the sparse results on ETH3D and South Building.
\rn{eth3d.registration}{\websfm{} and Metashape register every camera of every scene, the
low-texture interiors included; COLMAP misses one camera of playground}.
\websfm{} ran \rn{eth3d.webRepeats}{three times} on each scene, Metashape
\rn{eth3d.metaRepeats}{five times} and COLMAP \rn{eth3d.colmapRepeats}{five times}, and the
table gives the median of each tool's runs. A run whose median error is more
than \rn{eth3d.failFactor}{ten} times the median of the same tool's runs on that scene
counts as failed and is left out of that median. Metashape failed in
\rn{eth3d.metaFailed}{four of its 30 runs (two on office, one on playground and one on
terrace)}, with median errors of \rn{eth3d.metaFailRange}{0.3--2.4}\,m where its
other runs on the same scene were within millimetres, although every camera was
registered. Every run used the same script, settings and photographs; we did not
establish the cause. \websfm{} failed in \rn{eth3d.webFailed}{none},
and its runs on a scene differ by at most \rn{eth3d.webSpread}{0.03}\,mm,
Metashape's sound runs by up to \rn{eth3d.metaSpread}{0.74}\,mm. Against Metashape's sound runs, \websfm's median camera error is
\rn{eth3d.accuracySentence}{better on office, playground and South Building; behind on
courtyard, delivery\_area, pipes and terrace by 0.4--2.3\,mm}. COLMAP's median errors are
\rn{eth3d.colmapFactor}{three to ten} times \websfm's on the ETH3D scenes. \websfm{} takes
\rn{eth3d.metaTimeRange}{1.1--1.9} times Metashape's time and
\rn{eth3d.colmapTimeClause}{is faster than COLMAP on five of the six ETH3D scenes}
(Table~\ref{tab:eth3d}). Most of that time is detection and matching on the full
photos (Section~\ref{sec:system}): detecting at two thirds of the long side, at most
4,000\,px, as earlier versions did, is faster and leaves every ETH3D camera error larger.

\begin{table}[tbp]
  \centering\small
  \caption{Sparse reconstruction on ETH3D high-res and South Building: registered
  cameras and median camera-centre error against ETH3D's laser-scan cameras (mm) or
  COLMAP's model (model units); time for detection, matching and SfM (s). ``2 off'':
  registered, but more than five times the median error from the reference. Each tool
  ran on each scene repeatedly (\websfm{} \rn{eth3d.webRepeats}{three times}, Metashape
  \rn{eth3d.metaRepeats}{five times}, COLMAP \rn{eth3d.colmapRepeats}{five times}) and
  the table gives the median; ``2/5 failed'': runs with more than \rn{eth3d.failFactor}{ten} times the median
  error of the tool's runs on the scene, left out of the median.}
  \label{tab:eth3d}
  \resizebox{\linewidth}{!}{\generated{eth3d-sparse}{%
  \begin{tabular}{lllll}
    \toprule
    Scene & \websfm & COLMAP & Metashape & Time (W / C / M) \\
    \midrule
    courtyard      & 38/38 · 7.5 & 38/38 · 32 & 38/38 · \textbf{5.2} & 49 / 79 / 37 \\
    delivery\_area & 44/44 · 2.6 & 44/44 · 27 & 44/44 · \textbf{1.4} & 46 / 82 / 33 \\
    office         & 26/26 · \textbf{2.6} & 26/26 · 9.2 & 26/26 · 3.9 (2 off) & 19 / 33 / 18 \\
    pipes          & 14/14 · 1.6 & 14/14 · 4.9 & 14/14 · \textbf{1.1} & 19 / 18 / 10 \\
    playground     & 38/38 · \textbf{1.4} & 37/38 · 4.5 & 38/38 · 1.5 & 40 / 76 / 34 \\
    terrace        & 23/23 · 2.5 & 23/23 · 8.5 & 23/23 · \textbf{2.1} & 32 / 42 / 20 \\
    South Building & 128/128 · \textbf{0.0049} & reference & 128/128 · 0.0055 & 103 / -- / 88 \\
    \bottomrule
  \end{tabular}
  }}
\end{table}

On FIORD's 200° fisheye images, \websfm's self-calibrated focal length and principal
point agree with COLMAP's and Metashape's to about one pixel, and its median camera
error (\rn{fiord.webMedian}{0.160}\,\% of the scene span, the median of its
\rn{fiord.runs}{three} runs) is the lowest of the three tools. It registers
\rn{fiord.webRegistered}{104} of the \rn{fiord.total}{106} images against 106 for the
others, as it drops rays more than 75° off-axis.

\subsection{Drone surveys}\label{sec:drone}

Without any positions in the solve (Table~\ref{tab:drone-free}), the tools' order
depends on the block. On EuroSDR, Metashape's and ODM's camera centres are within
\rn{drone.EuroSDR.meta}{3.8 / 3.6}\,cm of the RTK positions (horizontal / vertical RMS),
\websfm's within \rn{drone.EuroSDR.web}{21.3 / 13.4}\,cm, and COLMAP's and GLOMAP's
heights are off by \rn{drone.EuroSDR.colmapV}{6.0--7.0}\,m. \websfm's error on EuroSDR
has two parts.\footnote{From the camera centres of the run in Table~\ref{tab:drone-free}, and of
the same job with the sub-pixel descriptor, after the similarity fit; the script is in the evidence
archive (Section~\ref{sec:availability}).} In height it
is a dome: a tilt and a quadratic bowl explain all but 3.3\,cm of its 13.4\,cm RMS, the
familiar error of self-calibration over a flat block of parallel nadir photographs, where
radial distortion trades against the block's curvature \citep{james2014mitigating}.
Horizontally, the cameras sit on average 12\,cm behind their RTK positions along the
direction of flight, reversing with each flight line, so a similarity transformation
cannot remove it. Its cause is \version's SIFT, which sampled each keypoint's descriptor on
the whole pixel its position truncates to rather than at its sub-pixel position: a bias
fixed in the image, which points opposite ways on the ground on alternate flight lines.
With the descriptor at the sub-pixel position, the default in versions after \version, the
offset vanishes (mean 0.0\,cm), the dome halves, and the cameras come within 5.6 / 7.7\,cm
of the RTK positions. On UseGeo, where every tool
starts from the dataset's own calibration,\footnote{UseGeo's photographs are distributed
undistorted and without a focal length in their metadata, so every tool was given the
dataset's calibration as its starting value and refined it in its own self-calibration.}
all five are within \rn{drone.UseGeo.hRange}{3.3--4.5}\,cm horizontally, and COLMAP and
GLOMAP are the closest in height. From detection to the sparse model,
\websfm{} takes \rn{drone.metaTimeRatio}{1.4--1.9} times Metashape's time and
\rn{drone.colmapTimeRatio}{0.13--0.46} times COLMAP's, every tool without positions in
the solve, one run each on the same machine.
COLMAP keeps \rn{drone.colmapPointsMore}{40--260}\,\% more sparse points than \websfm.

\begin{table}[tbp]
  \centering\small
  \caption{Drone blocks, no positions in the solve: camera centres against the
  reference after a similarity fit, horizontal / vertical RMS (cm); time for detection,
  matching and SfM (s), one run each.}
  \label{tab:drone-free}
  \generated{drone-free}{%
  \resizebox{\linewidth}{!}{\begin{tabular}{lllllll}
    \toprule
    Block & \websfm & COLMAP & GLOMAP & Metashape & ODM & Time (W / C / M) \\
    \midrule
    Quarry (347) & 20.3 / 13.4 & 49.5 / 84.7 & 49.0 / 86.4 & \textbf{13 / 12} & 58.0 / 11.6 & 331 / 1,104 / 308 \\
    PUTI (444)   & 26.5 / \textbf{14.6} & \textbf{24.0} / 65.0 & 176.1 / 83.6 & -- & 35.8 / 94.7 & 351 / 1,511 / -- \\
    UseGeo (224) & 3.8 / \textbf{6.1} & -- & -- & \textbf{3.3} / 8.5 & 4.5 / 16.6 & 261 / -- / 247 \\
    \bottomrule
  \end{tabular}}
  }
\end{table}

\begin{figure}[tbp]
  \centering
  \begin{subfigure}[t]{0.30\linewidth}
    \centering\includegraphics[height=4.9cm]{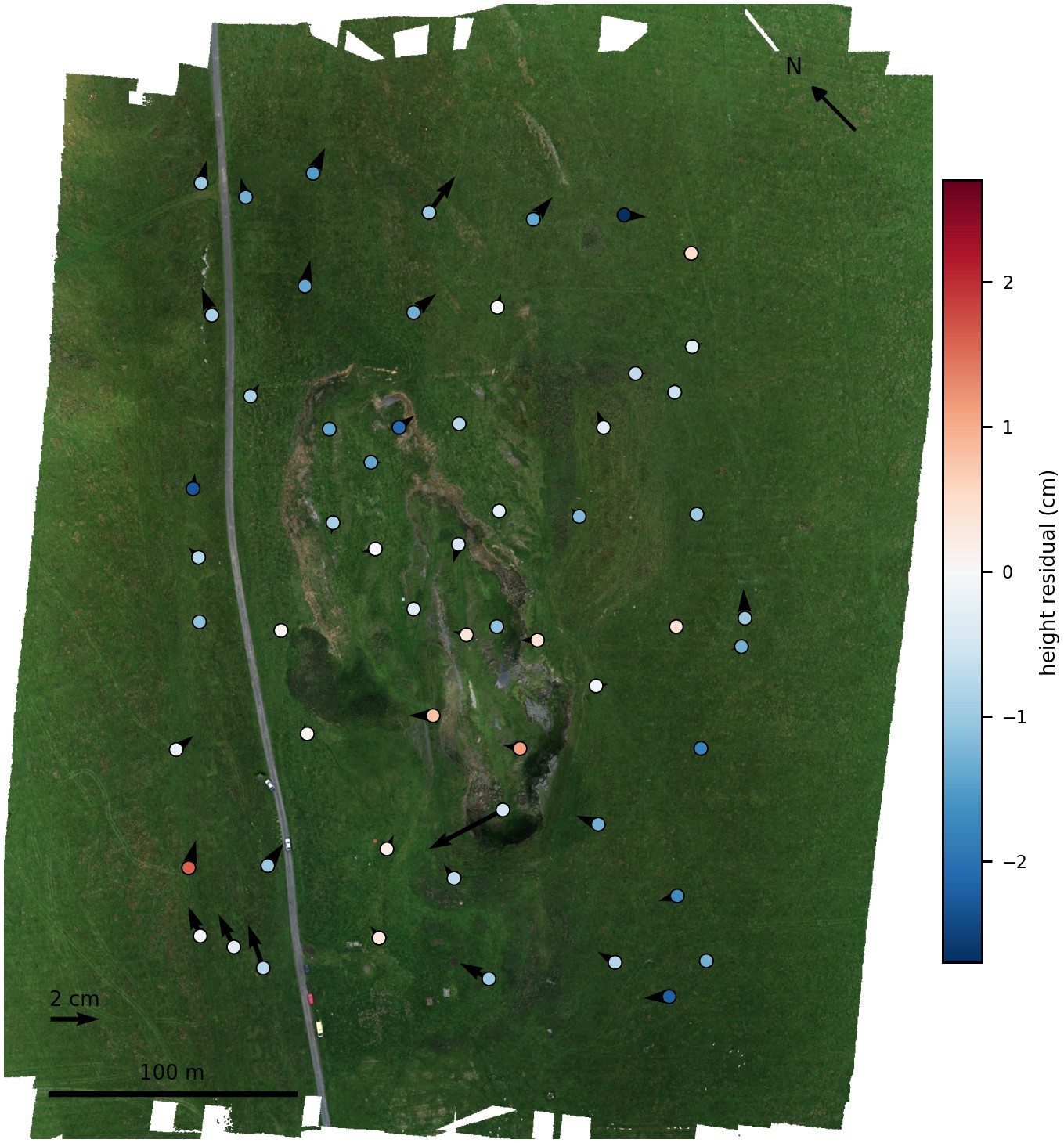}
    \caption{EuroSDR, RTK in the adjustment: orthophoto and the 58 checkpoints' residuals
    (arrows 1,000 times).}
  \end{subfigure}\hfill
  \begin{subfigure}[t]{0.67\linewidth}
    \centering\includegraphics[height=4.9cm]{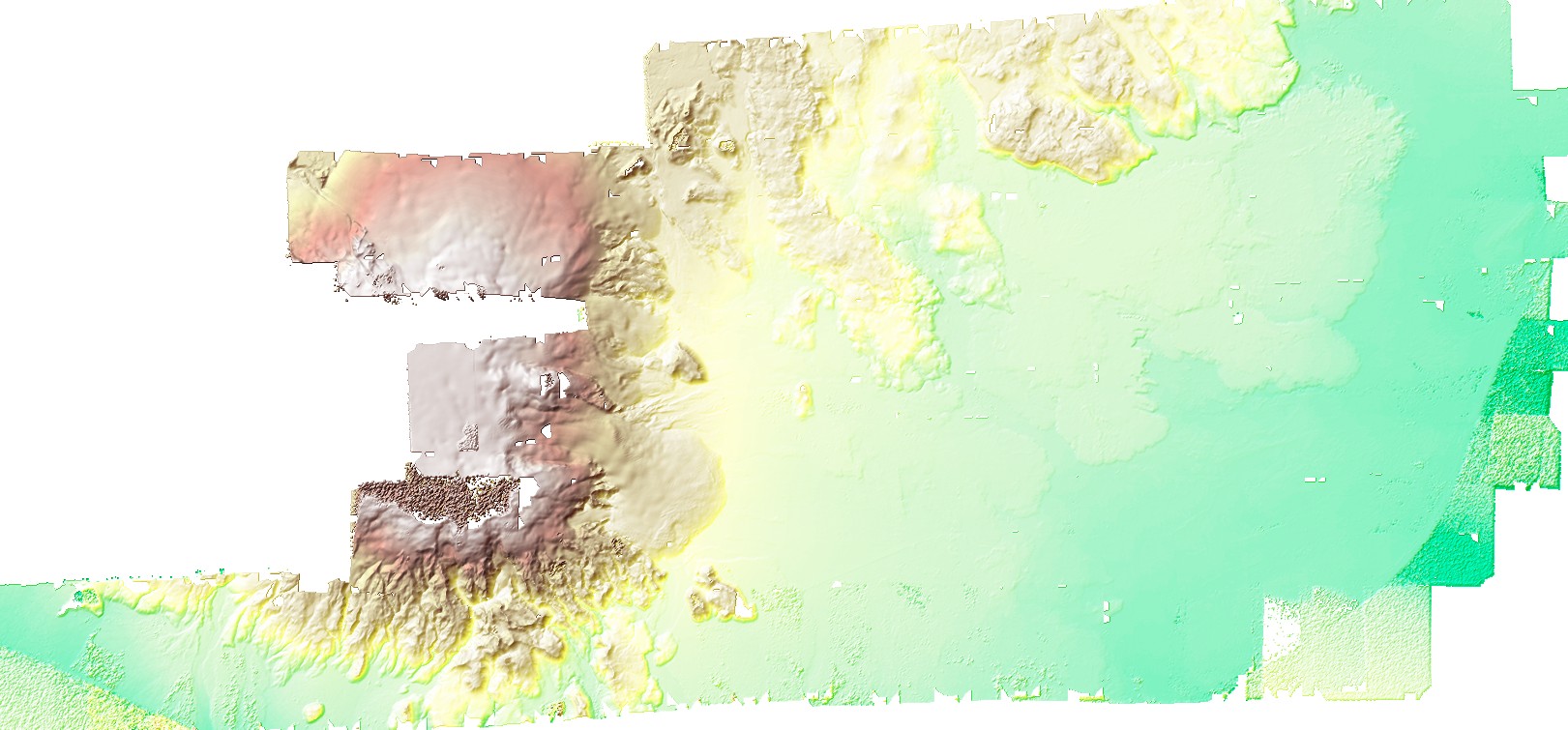}
    \caption{Iceland 1980: the DEM from 125 film scans, hillshaded (white: no value, mostly
    the ice cap).}
  \end{subfigure}
  \caption{Products of \websfm~\version{} at its defaults. Photographs: (a) EuroSDR and
  Newcastle University, CC BY 4.0; (b) Náttúrufræðistofnun, CC BY 4.0, prepared by HistoriX.
  Computed and drawn by scripts written with AI assistance (Section~\ref{sec:ai}).}
  \label{fig:products}
\end{figure}

With each camera's RTK position and its stated accuracy in the bundle adjustment, and
every GCP as a checkpoint (Table~\ref{tab:drone-rtk}), the two tools are level on
EuroSDR's 58 checkpoints: \websfm's are \rn{rtk.EuroSDR.web}{0.9 / 1.1}\,cm (horizontal /
vertical RMS) and Metashape's \rn{rtk.EuroSDR.meta}{1.0 / 1.6}\,cm, with mean height
errors of \rn{rtk.EuroSDR.webMean}{$-0.7$} and \rn{rtk.EuroSDR.metaMean}{$-1.5$}\,cm (Figure~\ref{fig:products}a).

\begin{table}[tbp]
  \centering\small
  \caption{Drone blocks with RTK camera positions in the bundle adjustment: checkpoints
  and cameras against RTK, horizontal / vertical RMS (cm); mean checkpoint height error
  (cm); time (s).}
  \label{tab:drone-rtk}
  \generated{drone-rtk}{%
  \begin{tabular}{llllll}
    \toprule
    Block & Tool & Checkpoints & Mean height & Cameras & Time \\
    \midrule
    \multirow{2}{*}{Quarry (9 checkpoints)} & \websfm & 4.6 / 21.6 & +21.2 & 6.3 / 4.4 & 327 \\
                                            & Metashape & \textbf{3.8 / 17.8} & +17.6 & \textbf{4.5 / 3.2} & 295 \\
    \multirow{2}{*}{PUTI (15 checkpoints)}  & \websfm & 3.7 / 7.8 & +5.5 & \textbf{0.5 / 0.9} & 346 \\
                                            & Metashape & \textbf{2.4 / 6.4} & +4.1 & \textbf{0.5} / 1.0 & 418 \\
    \bottomrule
  \end{tabular}
  }
\end{table}

\subsection{Historical aerial film}

On the two HistoriX sites, both tools have the GCPs in their bundle adjustment and every
fourth GCP is a checkpoint, the same split for each. On Casa Grande
(Table~\ref{tab:film}), \rn{film.cgSentence}{\websfm{} registers all 37 scans at its
defaults, Metashape 32; with more tie points and guided matching Metashape registers all
of them, and the checkpoints (horizontal / vertical RMS) are then 1.09 / 1.01\,m for
\websfm{} and 1.20 / 1.29\,m for Metashape}. An earlier Metashape run at the same settings registered 32 of them. \websfm's DEM has the lower NMAD over the cells it covers
(\rn{film.cgWebNmad}{0.59} against \rn{film.cgMetaNmadRange}{0.82--0.90}\,m) but covers
less of the reference area (\rn{film.cgWebCov}{41} against
\rn{film.cgMetaCovRange}{65--69}\,\%): it fills gaps of up to two cells and leaves larger
ones empty, where Metashape interpolates. As each DEM is scored on its own cells, these
numbers do not compare the tools on the same ground. On the cells every DEM covers
(Table~\ref{tab:film-common}; Metashape's miss only \rn{filmCommon.cgUncovered}{0.03}\,\%
of \websfm's), the typical error is level (NMAD \rn{filmCommon.cgWebNmad}{0.73} against
\rn{filmCommon.cgMetaNmads}{0.76 and 0.88}\,m), but \websfm's RMSE is about twice
Metashape's (\rn{filmCommon.cgWebRmse}{5.02} against
\rn{filmCommon.cgMetaRmses}{2.31 and 2.20}\,m): its DEM holds more large errors. On Iceland, Metashape registers
\rn{film.ilMetaReg}{all 125} scans against \websfm's \rn{film.ilWebReg}{123} and is
ahead horizontally by \rn{film.ilHDiff}{0.2}\,m; the vertical checkpoint errors are
\rn{film.ilWebV}{1.02} and \rn{film.ilMetaV}{0.97}\,m, and \websfm's DEM again covers less
of the area (Figure~\ref{fig:products}b). On the cells both Iceland DEMs cover, Metashape's is the more accurate
(RMSE / NMAD \rn{filmCommon.ilMeta}{14.57 / 1.29} against
\rn{filmCommon.ilWeb}{20.36 / 1.41}\,m).
COLMAP, without ground control in its adjustment, has vertical checkpoint errors of
\rn{film.cgColmapV}{14.1} and \rn{film.ilColmapV}{103}\,m.

\begin{table}[tbp]
  \centering\small
  \caption{Film DEMs against the reference on the cells every \websfm{} and Metashape DEM of
  the block covers (Casa Grande: \rn{filmCommon.cgCells}{340} million cells of the 1\,m
  reference; Iceland: \rn{filmCommon.ilCells}{646} million), RMSE / NMAD (m). Compare with
  Table~\ref{tab:film}, where each DEM is scored on its own cells.}
  \label{tab:film-common}
  \generated{film-common}{%
  \begin{tabular}{lll}
    \toprule
    Run & Casa Grande 1978 & Iceland 1980 \\
    \midrule
    \websfm & 5.02 / \textbf{0.73} & 20.36 / 1.41 \\
    Metashape, defaults & 2.31 / 0.76 & \textbf{14.57 / 1.29} \\
    Metashape, 80k points, guided matching & \textbf{2.20} / 0.88 & -- \\
    \bottomrule
  \end{tabular}}
\end{table}

\begin{table}[tbp]
  \centering\small
  \caption{Historical aerial film (HistoriX): registered scans, checkpoints
  (horizontal / vertical RMS, m), DEM against the reference (RMSE / NMAD, m) and the
  share of the reference area the DEM covers.}
  \label{tab:film}
  \generated{film}{%
  \resizebox{\linewidth}{!}{\begin{tabular}{lllll}
    \toprule
    Run & Scans & Checkpoints & DEM RMSE / NMAD & Coverage \\
    \midrule
    \multicolumn{5}{l}{\emph{Casa Grande 1978: 37 scans of $9139^2$\,px, 44 GCPs}} \\
    \websfm & \textbf{37/37} & 1.09 / 1.01 & \textbf{1.38 / 0.59} & 41\,\% \\
    COLMAP (GCP similarity fit) & \textbf{37/37} & 1.18 / 14.1 & 13.0 / 13.5 & -- \\
    Metashape, defaults & 32/37 & 1.20 / 0.95 & 9.06 / 0.82 & \textbf{69\,\%} \\
    Metashape, 80k points, guided matching & \textbf{37/37} & 1.20 / 1.29 & 3.79 / 0.90 & 65\,\% \\
    \midrule
    \multicolumn{5}{l}{\emph{Iceland 1980: 125 scans of $11425^2$\,px, 70 GCPs}} \\
    \websfm & 123/125 & 1.74 / 1.02 & \textbf{20.0 / 1.28} & 27\,\% \\
    COLMAP (GCP similarity fit) & \textbf{125/125} & 3.94 / 103 & -- & -- \\
    Metashape, defaults & \textbf{125/125} & \textbf{1.54 / 0.97} & 153.6 / 1.38 & \textbf{62\,\%} \\
    \bottomrule
  \end{tabular}}
  }
\end{table}

\begin{figure}[tbp]
  \centering
  \begin{subfigure}[t]{0.49\linewidth}
    \includegraphics[width=\linewidth]{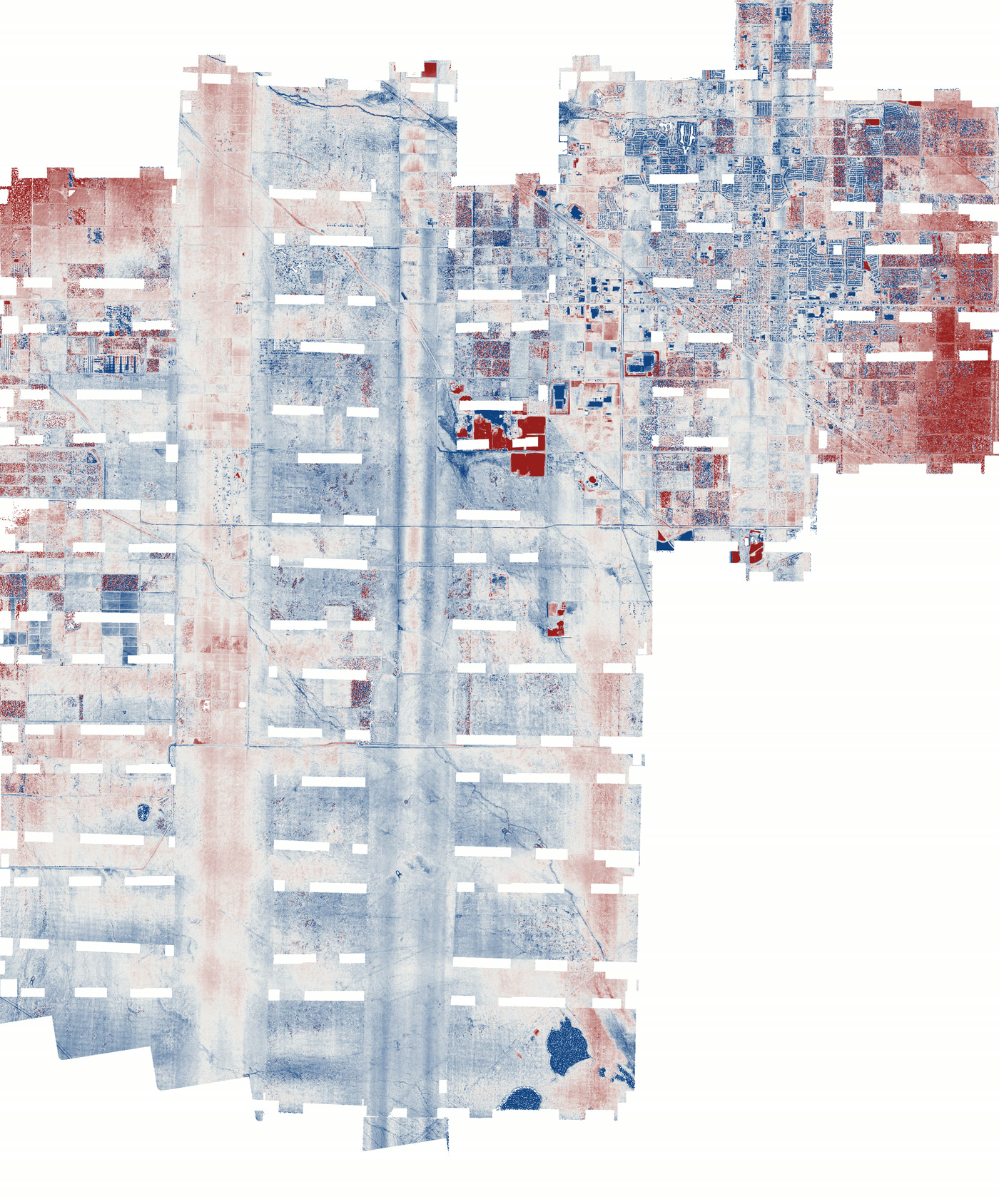}
    \caption{\websfm}
  \end{subfigure}\hfill
  \begin{subfigure}[t]{0.49\linewidth}
    \includegraphics[width=\linewidth]{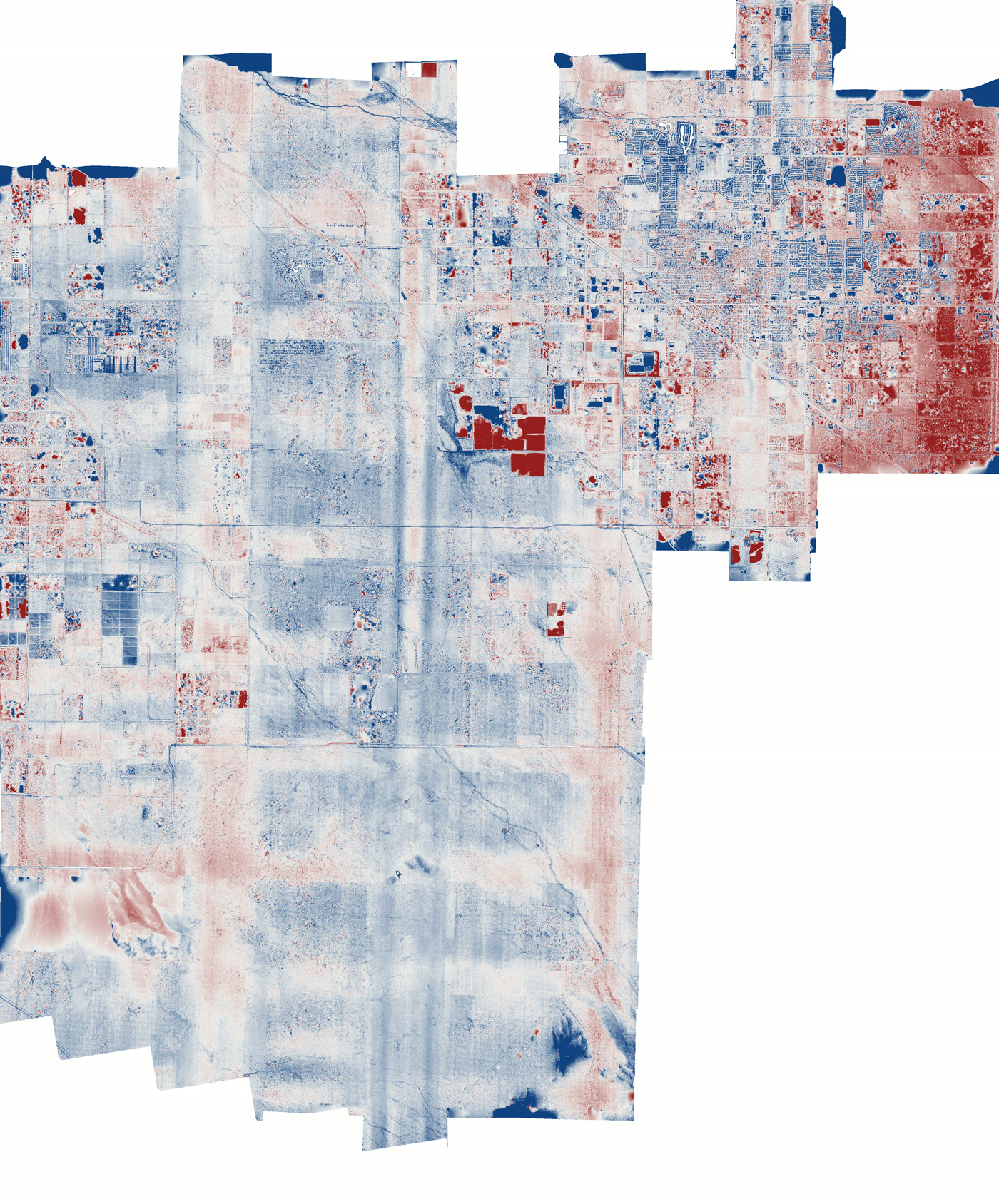}
    \caption{Metashape, defaults}
  \end{subfigure}\\[1mm]
  \begin{tikzpicture}
    \shade[left color={rgb,255:red,16;green,66;blue,129}, right color={rgb,255:red,240;green,239;blue,236}] (0,0) rectangle (2.5,0.22);
    \shade[left color={rgb,255:red,240;green,239;blue,236}, right color={rgb,255:red,150;green,30;blue,30}] (2.5,0) rectangle (5,0.22);
    \foreach \x/\l in {0/$-3$, 1.25/$-1.5$, 2.5/0, 3.75/$+1.5$, 5/$+3$\,m} \node[font=\scriptsize, below] at (\x,0) {\l};
    \node[font=\scriptsize, anchor=east] at (-0.15,0.11) {DEM $-$ reference};
  \end{tikzpicture}
  \caption{Casa Grande 1978: each tool's DEM minus the modern reference DEM on the same
  2\,m grid, without co-registration (white: no value). \websfm: mean
  \rn{cgFig.webMean}{$-0.44$}\,m, NMAD \rn{cgFig.webNmad}{0.73}\,m over the
  \rn{film.cgWebCov}{62}\,\% of the area its DEM covers; Metashape: mean
  \rn{cgFig.metaMean}{$-0.60$}\,m, NMAD \rn{cgFig.metaNmad}{0.78}\,m over its own cells,
  mean \rn{cgFig.metaBothMean}{$-0.23$}\,m and NMAD \rn{cgFig.metaBothNmad}{0.76}\,m over
  \websfm's. Blocks of colour are most likely land-use change since 1978; the alternating
  bands along the flight lines appear in both. Computed and drawn by scripts written with AI
  assistance (Section~\ref{sec:ai}).}
  \label{fig:cg-diff}
\end{figure}

Figure~\ref{fig:cg-diff} shows where the Casa Grande DEMs depart from the reference.
Fields, buildings and roads changed since 1978 and show as blocks of a metre or more,
most likely real change. Beneath them, whole strips along the flight lines sit up to
about a metre above or below the reference, alternating from strip to strip, in
Metashape's DEM as in \websfm's
(Figure~\ref{fig:cg-diff}b; over the cells both cover, the two difference maps correlate
with Spearman's $\rho = \rn{cgFig.spearman}{0.69}$, and with
$r = \rn{cgFig.pearson3m}{0.69}$ over the \rn{cgFig.within3m}{94}\,\% of them where both
differences are within $\pm3$\,m, figures that shared land-use change also contributes to). Both tools start from the
same calibration certificate and ground control, so the cause more likely lies in what
they share (film or scan deformation, the calibration, the control) than in either tool;
we have not established which.

As a demonstration rather than a benchmark, \websfm{} also processed 58 photographs of
Rachel Glacier, Antarctica, from the 1968 US Navy trimetrogon (TMA) survey without any
ground control, georeferencing the block only from matches against a Sentinel-2
orthophoto, with heights from the Reference Elevation Model of Antarctica
\citep{howat2019rema,howat2022remadata}.

\subsection{Dense reconstruction}\label{sec:dense}

\ifrunnumbers
Table~\ref{tab:dense} gives the dense results on ETH3D from the ground-truth cameras,
every cloud scored by ETH3D's own evaluator. At 2\,cm, \websfm's F1 is higher than
COLMAP's on \rn{dense.winsVsColmap}{?} scenes (mean \rn{dense.webMean}{?} against
\rn{dense.colmapMean}{?}) and higher than Metashape's at its Medium setting on
\rn{dense.winsVsMedium}{?} (\rn{dense.webAheadScenes}{?}; Metashape Medium's mean
\rn{dense.mediumMean}{?}, High's \rn{dense.highMean}{?}). \websfm{} takes
\rn{dense.timeVsMedium}{?} times Metashape's time at Medium and \rn{dense.timeVsHigh}{?}
times its time at High.
\else
Table~\ref{tab:dense} gives the dense results on ETH3D from the ground-truth cameras.
Against COLMAP, both scored with ETH3D's official evaluator, \websfm{} has the higher F1
at 2\,cm on five of six scenes (mean 66.2 against 58.4); at the same 2,000\,px
resolution its mean is 59.0, COLMAP being the more precise and \websfm{} the more
complete. Against Metashape, scored with a reimplementation of ETH3D's evaluator
(within about $\pm4$ points of the official one, so the tools compare but the levels
do not), the two are on a par at 5\,cm. At 2\,cm Metashape is more accurate on the open
outdoor scenes, while \websfm{} leads on the low-texture interiors (office, pipes).
\websfm{} takes 1.85 times Metashape's time at its Medium setting and half its time at
High.
\fi
\websfm's lead on the low-texture interiors is consistent with its planar priors
\citep{xu2020}, which carry plane hypotheses across plain walls where photo-consistency
gives no depth; we did not measure their effect per scene.

\begin{table}[tbp]
  \centering\small
  \caption{Dense reconstruction on ETH3D high-res from the ground-truth cameras, F1 at
  2\,cm (\%)\IfFileExists{tables/eth3d-dense.tex}{ by ETH3D's evaluator for every tool,
  with depth and fusion time (s); COLMAP at 2,000\,px.}{. Left: ETH3D's official
  evaluator. Right: a reimplementation (compare tools, not levels), with depth and fusion
  time (s).}}
  \label{tab:dense}
  \generated{eth3d-dense}{%
  \resizebox{\linewidth}{!}{\begin{tabular}{lcc|ccc}
    \toprule
    & \multicolumn{2}{c|}{official evaluator} & \multicolumn{3}{c}{reimplementation} \\
    Scene & \websfm & COLMAP & \websfm & Metashape Medium & Metashape High \\
    \midrule
    courtyard      & \textbf{74.3} & 66.7 & 69.7 · 159 & \textbf{81.8} · 104 & 83.7 · 393 \\
    delivery\_area & \textbf{71.9} & 69.5 & 76.5 · 185 & \textbf{83.5} · 93 & 84.1 · 353 \\
    office         & \textbf{62.4} & 39.0 & \textbf{63.7} · 114 & 56.4 · 60 & 54.0 · 209 \\
    pipes          & \textbf{53.7} & 39.2 & \textbf{57.7} · 85 & 47.2 · 46 & 46.6 · 171 \\
    playground     & 54.3 & \textbf{57.2} & 65.0 · 166 & \textbf{76.9} · 84 & 77.8 · 324 \\
    terrace        & \textbf{80.4} & 78.9 & 85.4 · 118 & \textbf{87.5} · 60 & 86.9 · 219 \\
    \midrule
    mean / total   & \textbf{66.2} & 58.4 & 69.7 · 827 & 72.2 · 447 & 72.2 · 1,669 \\
    \bottomrule
  \end{tabular}}
  }
\end{table}

On UseGeo, the dense clouds were compared with airborne LiDAR on flat ground after a
horizontal shift and a vertical offset. All three tools' clouds bend into a bowl towards
the block's edge (\rn{lidar.bowlWeb}{$-0.32$}\,m for \websfm, \rn{lidar.bowlMeta}{$-0.54$} for Metashape, \rn{lidar.bowlOdm}{$-0.43$} for ODM). As all
three show it, its cause is more likely in what they share, the reference orientations
or the LiDAR heights, than in one tool; we have not established which. Away from the
bowl, Metashape's and ODM's clouds are closer to the LiDAR (median \rn{lidar.domeMeta}{2.1} and \rn{lidar.domeOdm}{2.2}\,cm against
\rn{lidar.domeWeb}{2.9}\,cm); \websfm's cloud has \rn{lidar.pointsRatio}{two to three and a half} times as many points.

\subsection{The whole pipeline: time and memory}\label{sec:scale}

Table~\ref{tab:pipeline} gives each tool's time from photographs to dense cloud, DSM,
orthophoto and textured mesh at its defaults, on UseGeo. At these defaults \websfm{}
finishes first, but the products differ. \websfm{} and Metashape compute depth at a
quarter of the photo size, ODM at an eighth. \websfm's default mesh has 0.64 million
triangles, Metashape's 9.2 million and ODM's at most 0.2 million. \websfm's orthophoto
has a cell of two photo pixels (12,415\,px on the long side) and its DSM stops at
8,192\,px; Metashape builds its orthophoto at the photos' ground resolution and its DSM
at four times that, ODM both at 5\,cm. The totals therefore show what each tool delivers
in what time without tuning, the out-of-the-box turnaround; they do not show that
\websfm's implementation is faster.
Its peak memory, \rn{pipe.webPeak}{14}\,GiB for the browser tab, is close to Metashape's
(\rn{pipe.metaPeak}{14}) and well below ODM's (\rn{pipe.odmPeak}{36}).

\begin{table}[tbp]
  \centering\small
  \caption{Out-of-the-box turnaround: the whole pipeline at each tool's defaults, positions in the solve: time (s)
  by stage, peak memory (GiB), dense points. \websfm's total includes copying the
  photographs into browser storage. The defaults differ in depth-map resolution, mesh
  size and raster size (see text).}
  \label{tab:pipeline}
  \generated{pipeline}{%
  \resizebox{\linewidth}{!}{\begin{tabular}{llrrrrrrrr}
    \toprule
    Block & Tool & Total & SfM & Dense & Mesh & Texture & DSM+ortho & Peak & Points \\
    \midrule
    \multirow{3}{*}{Quarry (347)} & \websfm & \textbf{2,094} & 391 & 1,220 & 47 & 194 & 208 & 13 & 73\,M \\
     & Metashape & 2,858 & 290 & 1,038 & 717 & 328 & 486 & \textbf{10} & 27\,M \\
     & ODM & 3,927 & 1,551 & 320 & 497 & 1,058 & 217 & 28 & 22\,M \\
    \midrule
    \multirow{3}{*}{PUTI (444)} & \websfm & \textbf{3,011} & 500 & 1,890 & 65 & 242 & 259 & 23 & 142\,M \\
     & Metashape & 3,887 & 351 & 1,161 & 1,254 & 348 & 773 & \textbf{13} & 77\,M \\
     & ODM & 6,097 & 2,733 & 465 & 346 & 1,738 & 254 & 36 & 34\,M \\
    \midrule
    \multirow{3}{*}{UseGeo (224)} & \websfm & \textbf{2,943} & 474 & 1,660 & 55 & 289 & 414 & \textbf{13} & 102\,M \\
     & Metashape & 4,066 & 261 & 1,555 & 1,079 & 403 & 767 & 14 & 50\,M \\
     & ODM & 4,737 & 1,541 & 440 & 437 & 2,030 & 100 & 41 & 29\,M \\
    \bottomrule
  \end{tabular}}}
\end{table}

On the 1,940 photographs of Mill19's building scene, \websfm{} ran from photographs to
orthophoto and mesh in one browser tab at its defaults in \rn{mill.time}{3\,h\,26\,min}, with a peak memory
of \rn{mill.peak}{16.8}\,GiB: \rn{mill.cameras}{1,940} cameras registered, \rn{mill.sparse}{1.36} million sparse points, \rn{mill.depthMaps}{1,940} depth maps
(\rn{mill.depthGB}{27}\,GB) and a dense cloud of \rn{mill.points}{160} million points. Against the reference
positions, the cameras' median error is \rn{mill.medianH}{0.24}\,m horizontally and
\rn{mill.medianV}{0.15}\,m vertically. Depth maps took \rn{mill.depthShare}{40}\,\% of
the time and the orthophoto \rn{mill.orthoShare}{30}\,\%, on an otherwise idle machine.
No limit was reached (Section~\ref{sec:discussion}).

This block shows capacity, not speed or accuracy against the other tools: Metashape,
at its defaults and untuned for this block, aligned 704 of the 1,940.

\subsection{Held-out blocks}\label{sec:heldout}

The held-out blocks were run only at the cited version, after every default was fixed;
\websfm's results are the median of its three runs (Tables~\ref{tab:strecha}
and~\ref{tab:heldout}).

On Strecha's close-range sets, \websfm{} registers every camera of every set, as COLMAP
and Metashape do. Its median camera error is smaller than Metashape's on three sets
(Herz-Jesu-P25, entry-P10, castle-P30) and larger on three (fountain-P11 by 0.15\,mm,
Herz-Jesu-P8 and castle-P19 by 5--7\,mm), and smaller than COLMAP's on five. On the
development sets of its kind, ETH3D, Metashape is ahead on five of six scenes by less than
a millimetre, so the held-out sets show no advantage for \websfm{} on the data it was
developed on.

On helenenschacht, with its RTK positions in the adjustment and every GCP a checkpoint,
\websfm's checkpoints are 4.4\,cm horizontally and 8.6\,cm vertically, against
\rn{rtk.EuroSDR.web}{0.9 / 1.1}\,cm on the development block EuroSDR
(Table~\ref{tab:drone-rtk}). Metashape's, with the same positions and accuracies, are
2.35\,m too low. The difference lies in the self-calibration: Metashape keeps the focal
length near the nominal 4,404\,px (4,372\,px), \websfm{} calibrates 4,197\,px, and on a
block flown at a constant 50\,m above ground a focal length 4\,\% too long sinks the
ground by about 2\,m. Fixing Metashape's focal length at the nominal value makes its error
larger (2.76\,m); fixing its whole calibration at \websfm's brings its checkpoints to
4.7\,cm horizontally and 15.2\,cm vertically. We did not establish why Metashape's
calibration stays near the nominal value here. A single GCP used as control would hide
such an error, which is why every GCP is a checkpoint.

On the KH-9 satellite block, four scans with five checkpoints, \websfm's checkpoints are
the closer (7.8 / 8.2\,m against 9.6 / 9.8\,m), but its DEM is the poorer: 71.0\,m RMSE
against Metashape's 22.2\,m, over 44 against 64\,\% of the area. On the development film
blocks, on the same ground, its typical DEM error was level with Metashape's on Casa
Grande and behind on Iceland (Table~\ref{tab:film-common}); on KH-9 it is further behind.
The film defaults were developed on aerial frame scans, not on satellite scans at a
quarter of their size.

\begin{table}[tbp]
  \centering\small
  \caption{Held out, close range: Strecha's six sets, registered cameras and median
  camera-centre error against the ground-truth cameras (mm); time (s).}
  \label{tab:strecha}
  \generated{strecha}{\todo{run make-tables.mjs --published}}
\end{table}

\begin{table}[tbp]
  \centering\small
  \caption{Held out, drone and satellite film: helenenschacht with RTK positions in the
  bundle adjustment and all five GCPs as checkpoints (cm); the KH-9 block of Iceland with
  every fourth GCP as a checkpoint (m) and its DEM against the reference.}
  \label{tab:heldout}
  \resizebox{\linewidth}{!}{\generated{drone-heldout}{\todo{run make-tables.mjs --published}}}\\[2mm]
  \generated{film-heldout}{\todo{run make-tables.mjs --published}}
\end{table}

\subsection{Bundle adjustment}\label{sec:ba}

To separate the solver from the rest of the pipeline, \websfm's bundle adjustment was
run on the 98 problems of Bundle Adjustment in the Large \citep{agarwal2010}, from their
published starting points, against Ceres~2.2 \citep{agarwal2023ceres} with its sparse
Schur solver, both minimising the same cost on 20 threads with up to 100 iterations
(Table~\ref{tab:bal}). Both finished \balFinished{} problems within two hours.
On \balWithinOne{} of them \websfm{} ends within 1\,\% of Ceres' cost or below it; the
median difference is \balCostMedian. It takes a median \balTimeMedian{} times Ceres' time,
about \balTimeSmall{} times below 500 cameras and \balTimeLarge{} times above 1,000. Where \websfm{} ends well below Ceres, Ceres stopped at a higher cost:
\balCeresStopped. We ran Ceres with its defaults and the sparse Schur solver and did not
tune it per problem, so these say how the two compare as configured here, not that
\websfm's solver finds better minima. The times are from a run at \version{} on an
otherwise idle machine.

\begin{table}[tbp]
  \centering\small
  \caption{Bundle Adjustment in the Large against Ceres 2.2 (sparse Schur): final cost
  and time relative to Ceres.}
  \label{tab:bal}
  \generated{bal}{%
  \begin{tabular}{lrlrlr}
    \toprule
    Set & Problems & Cameras & Cost (median) & Worst & Time (median) \\
    \midrule
    Ladybug   & 31 & 49--1,723 & $+0.00005$\,\% & $+4.0$\,\% & 1.51$\times$ \\
    Trafalgar & 14 & 21--257   & $+0.00004$\,\% & $+0.3$\,\% & 1.15$\times$ \\
    Dubrovnik & 16 & 16--356   & $+0.008$\,\%   & $+2.6$\,\% & 0.94$\times$ \\
    Venice    & 29 & 52--1,778 & $-0.07$\,\%    & $+10$\,\%  & 2.31$\times$ \\
    Final     & 5 of 8 & 93--1,936 & $-0.003$\,\% & $+0.002$\,\% & 1.19$\times$ \\
    \midrule
    All       & 95 of 98 & & $+0.00004$\,\% & & 1.40$\times$ \\
    \bottomrule
  \end{tabular}
  }
\end{table}

The largest problems are where the browser's memory limit matters. The reduced matrix
of final-1936 alone is 2.2\,GB, too large to factor within 4\,GiB, so \websfm{} solves such
problems with the implicit solve (Section~\ref{sec:browser}). Natively, final-1936 takes
\bal{final-1936}{web}\,s against Ceres' \bal{final-1936}{ceres}\,s, at the same cost
(\bal{final-1936}{cost}); final-4585 takes \bal{final-4585}{web}\,s against
\bal{final-4585}{ceres}\,s and ends \bal{final-4585}{cost} below Ceres; final-13682, the
largest, takes \bal{final-13682}{web}\,s. In an earlier, separate run in Chrome,
final-1936 took 1.4 and final-4585 1.1 times their native time in that run, using 1.1 and
2.0\,GB.

\subsection{The cost of the browser}\label{sec:cost}

Table~\ref{tab:ablation} runs a close-range block (ETH3D courtyard, 38 photographs) from
detection to the dense cloud with parts of the browser's support switched off in turn,
one run each, on the machine of Section~\ref{sec:setup}, at \version{}. Without WebGPU, the steps that use the graphics card run on the CPU in
WebAssembly: matching takes \rn{abl.cpuMatch}{8.6} times as long and depth maps
\rn{abl.cpuDepth}{15} times, so that the two take nearly the whole run. Served
without cross-origin isolation, the page has no shared memory and the bundle adjustment
runs single-threaded: the sparse stage takes \rn{abl.singleSparse}{1.2} times as long, but
on a block this small it is only \rn{abl.singleSparseShare}{6}\,\% of the run. With a
single worker as well, detection takes \rn{abl.serialDetect}{3.8} times as long and
fusion \rn{abl.serialDense}{3.2} times. In Firefox~159 (Playwright's build, Linux) the
graphics device was lost seconds into matching; matching finished on the CPU, but the
remaining depth maps were skipped rather than computed on the CPU, a fault in how
\websfm{} recovers from a lost device, so the table leaves Firefox out.

\paragraph{A laptop.} On the laptop of Section~\ref{sec:setup}, the same block's sparse
and dense jobs (\rn{laptop.sparseRuns}{three} runs each) ran unchanged on its integrated
graphics card, with no fallback to the CPU and no memory warning. The sparse model is the
workstation's, camera for camera and point for point; the depth maps differ in
floating-point detail, the fused cloud has \rn{laptop.densePointsDiff}{0.02}\,\% fewer
points, and ETH3D's evaluator gives it the same F1 at 2\,cm, \rn{laptop.f1}{80.5}\,\%.
Results repeat exactly on each machine. The sparse job takes
\rn{laptop.sparseFactor}{1.1} and the dense job \rn{laptop.denseFactor}{2.0} times the
workstation's time: the laptop's CPU is the faster (detection
\rn{laptop.detectFactor}{0.6}, SfM \rn{laptop.reconFactor}{0.5}, fusion
\rn{laptop.fusionFactor}{0.7} times), its graphics card the slower (matching
\rn{laptop.matchFactor}{1.6}, depth maps \rn{laptop.depthFactor}{2.2} times).

\begin{table}[tbp]
  \centering\small
  \caption{The cost of the browser: time per stage (s), one run each, with parts of the
  browser's support switched off in turn. Against the first row: without WebGPU (the
  CPU path); without WebAssembly threads (the page served without cross-origin
  isolation); without threads and with a single worker.}
  \label{tab:ablation}
  \resizebox{\linewidth}{!}{\generated{ablation}{\todo{run make-tables.mjs --published}}}
\end{table}

\section{Discussion}\label{sec:discussion}

\websfm{} comes closest to the reference tools in sparse reconstruction, the part of the
pipeline that decides geometric accuracy. Its median camera errors on
the six ETH3D scenes are \rn{eth3d.behindRange}{0.05--1.10}\,mm larger than those of
Metashape's sound runs and smaller than COLMAP's at its defaults. They repeat between runs
to within \rn{eth3d.webSpread}{0.03}\,mm, while Metashape failed in
\rn{eth3d.metaFailed}{four of its 30 runs}: for a user who runs a block once, a result that repeats has
a value of its own beside the last millimetre. On the EuroSDR drone block,
\rn{rtk.discussClose}{its checkpoints with RTK are a few centimetres behind Metashape's},
and on film its checkpoints are close to
Metashape's where both register every scan.

The gap that remains is mostly to Metashape. Its sound runs place the cameras more accurately on
\rn{eth3d.metaAheadScenes}{every ETH3D scene} in less time, and its dense clouds are more
accurate at 2\,cm on most open outdoor scenes. Without positions in the solve,
\websfm's cameras on the EuroSDR block are several times farther from the RTK positions
than Metashape's and ODM's, from a dome in height and an offset along the flight
direction, which versions after \version{} remove (Section~\ref{sec:drone}). On
film, Metashape's DEMs are the more accurate on the ground both cover: their RMSE is lower
on both development blocks, their NMAD level on Casa Grande and lower on Iceland.
\websfm{} keeps fewer sparse points than COLMAP, and its DEMs cover less area over low
texture (snow, ice, uniform ground): by default it leaves gaps wider than two cells
empty, keeping measured surface apart from interpolated surface, which a user may or may
not want.

These shortfalls belong to the implementation; other limits are set by the browser
itself. The 4\,GiB of a 32-bit WebAssembly module bound the
bundle adjustment at an estimated 9,500 cameras for aerial blocks, and some sizes of dense
fusion, until browsers and toolchains support 64-bit WebAssembly. WebGPU is not yet available in every browser,
and without it depth maps take \rn{abl.courtyard.cpuDepth}{15} times as long
(Section~\ref{sec:cost}). Photographs must be copied into the
browser's storage in most browsers, which costs time and disk space.

The same platform is also what makes the software useful. With nothing to install and
nothing to upload, \websfm{} can run on managed computers where installing software is not allowed, in
teaching, where every student opens the same link, on images that may not leave the
machine, and in the field, to check a block before leaving the site. Each release stays
online at its own address, so a result can be reproduced with the version that produced
it, and the established formats let it stand in for one step of an existing workflow,
such as aligning photographs for a Gaussian-splatting tool. These are uses the design
allows; we have not evaluated them with users.

\paragraph{Limitations of this evaluation.}\label{sec:limits} These are limits of what
was measured, not of the software. All results come from one workstation with one NVIDIA
graphics card, in Chromium, except one close-range block repeated on one laptop with an
integrated graphics card in Chrome and the Firefox runs, both in Section~\ref{sec:cost}. Most sets were used
during development; three are held out (Section~\ref{sec:heldout}). The tools ran at
their defaults, which do not ask for the same work (Section~\ref{sec:setup}) and are not
each tool's best result; we did not run them at matched settings. The whole pipeline was
timed on one drone block and the browser's cost on one close-range block; the bundle
adjustment's time in Chrome against its native build was measured with code a few weeks
older than the cited version. Some reference runs
are from earlier dates than \websfm's.

\section{Conclusion}

A complete photogrammetric pipeline, from photographs to georeferenced dense clouds,
DEMs, orthophotos and textured meshes, can run in a web browser and come within about a millimetre of
established desktop software in camera accuracy on close-range scenes, with results that
repeated from run to run, and close to it on drone and historical film blocks with
ground control or RTK, while trailing it in dense accuracy on open outdoor scenes. The
browser's 4\,GiB memory space is the main limit, and explicit memory budgets and a bundle
adjustment that changes solver by memory keep a 1,940-photo block within it. Future work
is, first, to measure the pipeline on more hardware and browsers, and with users, in
teaching and in the field; and second, to address the limits found here: the
self-calibration of nadir drone blocks flown without positions, the
large DEM errors on film and satellite scans, the time depth maps take, and the 32-bit
memory space.

\section*{Software and data availability}\label{sec:availability}

\websfm{} is open source under the MIT licence at \url{https://github.com/fdahle/websfm}.
Version \version, evaluated here, is archived at \swdoi{\versiondoi} and runs at
\url{https://websfm.app/v/\version/}. The benchmark configurations, the records, logs and
scores of every tool's runs, and the scripts that score them and make the tables are
archived at \swdoi{\datadoi}, as far as the image sets' terms allow: Mill19's runs are not
included. The image sets are available from their providers (Table~\ref{tab:datasets}).

\section*{Use of AI-assisted tools}\label{sec:ai}

\emph{Software development.} \websfm{} was developed with substantial help from an AI
coding assistant (Anthropic's Claude Code with the models Claude Opus 4.8, Opus 5 and
Opus 5.5, and Fable 5.2 for two changes; June to December 2026), under the author's
direction: the author decided the system's design, the methods and the evaluation, and
reviewed and tested the code.

\emph{Manuscript preparation.} The same assistant (Claude Opus 5.5, November and December
2026) drafted text from the author's outline and notes, wrote the benchmark, scoring and
table scripts, drew the diagrams and the figures made from data, searched the literature,
and checked the references against Crossref. Screenshots and orthophotos are unedited
outputs of the application; no image of evidence was generated or altered with AI. It did not decide the research question, the
evaluation design or the conclusions.

\emph{Responsibility and verification.} The author read and revised all text, checked
the numbers against the benchmark output and the cited sources against what they are cited
for, and is responsible for the content. The
reliability of the results rests on the verification described in
Section~\ref{sec:verification} and on the comparisons with independent reference data in
Section~\ref{sec:results}, which apply however the code was written.

\section*{Acknowledgements}

AI assistance is described under \emph{Use of AI-assisted tools}.

We thank the providers of the image sets: the ETH3D team, EuroSDR and Newcastle
University (the RPAS benchmark), the UseGeo team (FBK and partners), the FIORD authors, the Mega-NeRF authors (Mill19),
Strecha et al., the HistoriX organisers, the U.S. Geological Survey (EROS),
Náttúrufræðistofnun (Natural Science Institute of Iceland) and OpenDroneMap. DEMs
provided by the Byrd Polar and Climate Research Center and the Polar Geospatial Center
under NSF-OPP awards 1043681, 1542736, 1543501, 1559691, 1810976, and 2129685.
This research received no specific funding.

\renewcommand{\bibfont}{\small}
\setlength{\bibsep}{2pt plus 0.3ex}
\bibliographystyle{plainnat}
\bibliography{app-refs,paper-refs}

\end{document}